\documentclass[preprint,12pt]{elsarticle}

\usepackage{amssymb}
\usepackage{amsthm}

\usepackage{lineno}

\usepackage[font=footnotesize,labelfont=bf]{caption}
\usepackage[font=footnotesize,labelfont=bf]{subcaption}
\usepackage{amsmath}
\usepackage{algorithm}
\usepackage{algpseudocode}
\usepackage{setspace}
\usepackage{booktabs}
\usepackage[acronym]{glossaries}

\usepackage{graphicx}
\usepackage{multirow}

\newacronym{cnn}{CNN}{Convolutional Neural Network}

\journal{Building and Environment}

\begin{document}

\begin{frontmatter}

\title{Automated Pre-Inspection of Building Energy Efficiency from Street-View Imagery\tnoteref{t1}}
\tnotetext[t1]{This is the accepted manuscript of an article accepted for publication in \emph{Building and Environment}. This version is made available under the CC BY-NC-ND 4.0 licence.}

\author[inst1]{Yuandong Pan \corref{cor1}}

\affiliation[inst1]{organization={School of Engineering, Stanford University},%
            addressline={Y2E2 Building, 473 Via Ortega}, 
            city={Stanford},
            postcode={94305}, 
            state={California},
            country={United States}
            }

\cortext[cor1]{Corresponding author}

\begin{abstract}

Maintaining national housing stocks at scale is constrained by the cost of in-person Energy Performance Certificate (EPC) inspections. Image-based methods cannot replace formal EPC assessment, since attributes such as insulation and building services are not visible from the exterior. However, the visible component of energy efficiency provides a strong signal for automated pre-inspection. 
This paper presents HOVE, a multi-modal framework that predicts EPC-aligned efficiency ratings from street-view imagery by fusing supervised visual features with semantic attributes extracted by a vision-language model (VLM). HOVE introduces observability-aware gating, which weights each attribute by its facade visibility, and hierarchical dual-head classification with a Kullback--Leibler consistency loss. On the dataset of 3{,}912 UK buildings, HOVE outperforms same-backbone visual-only baselines by 0.9 to 1.9 macro-F1 points, consistently over 10 training seeds and under leave-one-city-out evaluation, and exceeds zero-shot and LoRA-tuned VLM baselines by larger margins.
Beyond the label, HOVE reports for each building the extracted facade attributes behind the prediction, which a visual-only classifier cannot provide. A VLM used directly as a classifier offers similar output, but at far lower accuracy.
These properties support scalable retrofit prioritisation as a complement to formal EPC inspection.

\end{abstract}

\begin{highlights}
\item Automated pre-inspection framework for building energy efficiency from street-view imagery
\item Vision-language model used as structured attribute extractor, not direct classifier
\item Gains hold over 10 seeds, three backbones and a city withheld from training
\item Hierarchical dual-head classifier produces both fine and coarse-grained predictions
\item Supports finding inefficient buildings as a complement to in-person EPC inspection
\end{highlights}


\end{frontmatter}

\section{Introduction}
\label{sec:intro}

The buildings and construction sectors play a crucial role in addressing climate change. In 2022, they jointly accounted for 30\% of global final energy consumption and 27\% of total energy sector CO\textsubscript{2} emissions \citep{iea2023buildings}. To support decarbonisation targets, governments worldwide have introduced systematic energy assessment frameworks for residential and commercial properties. In the United Kingdom, the Energy Performance Certificate (EPC) scheme was established under the Energy Performance of Buildings (England and Wales) Regulations 2012 \citep{regulations2012}, classifying buildings on a scale from A (most efficient) to G (least efficient) to inform retrofit decisions, property transactions, and policy compliance. Similarly, under the Energy Performance of Buildings Directive (2010/31/EU), all EU member states are required to establish independent EPC control systems \citep{eu2010}. Identifying buildings with poor energy performance is a prerequisite for targeted retrofit interventions, yet current assessment methods rely on in-person surveys and standardised calculation procedures such as the UK's Reduced Data Standard Assessment Procedure (RdSAP) \citep{uksap}. Each domestic EPC requires an on-site survey of 30 to 60 minutes by an accredited assessor and costs £65 to £120 \citep{elmhurst2022epc, est2026epc}. In England, EPCs currently cover around 71\% of the housing stock \citep{mhclg2026epcstats}, and each certificate expires after ten years \citep{regulations2012}. Automated pre-inspection methods that can prioritise inspection effort, rather than replace the inspection itself, are therefore of substantial practical value to housing authorities, retrofit programmes, and building stock management workflows.

Street-level imagery, widely available through platforms such as Google Street View, offers a promising low-cost data source for scalable building characterisation. Facade images can reveal a range of observable building attributes, such as construction era, wall material, window type, and roof form, that correlate with energy performance, providing a rapid and inexpensive means of pre-screening buildings before committing to a full in-person inspection. Recent advances in vision-language models (VLMs), including GPT-4o \citep{chatgpt}, Qwen2.5-VL \citep{bai2025qwen25vltechnicalreport}, and LLaVA \citep{liu2023visualinstructiontuning}, have demonstrated strong capabilities in interpreting complex visual scenes and generating structured responses about image content. By integrating visual perception with linguistic reasoning, VLMs offer a natural mechanism for extracting semantic building attributes from facade photographs without task-specific supervised training. 

However, image-based methods, including those built on VLMs, cannot replace formal EPC assessment. Many attributes critical to EPC assessment, such as wall insulation type, cavity fill status, and loft insulation depth, are partially or wholly invisible from the exterior, meaning that even a highly capable VLM cannot reliably estimate them from street-level imagery alone \citep{doi:10.1061/9780784486443.029}. This paper refers to this gap between what is physically visible in a facade image and what is needed to determine energy performance as the observability bottleneck. Rather than attempting to overcome this limit, an effective image-based system should engage with it directly, modulating the use of each visual cue according to how reliably it can be observed to support, not substitute, in-person assessment.

To address the observability bottleneck and improve image-based pre-inspection of building energy efficiency, this paper proposes HOVE (Hierarchical Observability-aware Vision-language fusion with visual Encoding), a trainable multi-modal framework that automates the pre-screening stage of the EPC inspection workflow. HOVE combines a supervised visual encoder with a small, locally deployable open-weight VLM (Qwen2.5-VL-7B \citep{bai2025qwen25vltechnicalreport}), an architectural choice that supports reproducible, large-scale deployment by housing authorities and retrofit programmes without reliance on commercial Application Programming Interface (API) access. 
Specifically, this paper contributes the following.

\begin{enumerate}
    \item HOVE, a locally deployable framework for EPC pre-inspection that fuses features from a supervised visual encoder with semantic building attributes extracted by an open-weight VLM through a Multilayer Perceptron (MLP) fusion network, weights each attribute by a declared observability prior through a gate, and predicts fine and coarse EPC classes from one model through a dual head coupled by a Kullback-Leibler (KL) consistency term.
    \item Evidence, through the concept of observability, of what street-level facade imagery can and cannot reveal about energy performance. Gains from the fused attributes concentrate on the facade-visible wall attributes and are almost absent for the roof in street view images.
    \item A comprehensive application-oriented evaluation of facade imagery as an EPC pre-inspection tool, with the main comparisons repeated over 10 training seeds, a leave-one-city-out test of transfer, an operational evaluation under an inspection budget, and a reference comparison with commercial models.
\end{enumerate}

This paper evaluates HOVE on a multi-city UK dataset of 3,912 buildings from Cambridge, Oxford, and York, paired with official EPC records. Across three visual backbones (ResNet-50 \citep{he2016deep}, ViT-B/16 \citep{dosovitskiy2021vit}, EfficientNet-B0 \citep{tan2019efficientnet}) and two label resolutions (fine and coarse), HOVE improves over both visual-only supervised baselines and direct VLM classifiers, with gains over the same-backbone visual-only model that are significant over 10 training seeds on every backbone, with the strongest configuration (ResNet-50) achieving 30.0\% fine-label and 46.1\% coarse-label average macro-F1 across four energy-related prediction targets. The results support HOVE as a scalable pre-inspection tool that complements, rather than replaces, the in-person assessment procedures mandated by EPC frameworks.

The remainder of this paper is organised as follows: Section~\ref{sec:background} reviews related work; Section~\ref{sec:method} details the proposed HOVE framework; Section~\ref{sec:experiments-results} presents the experimental design and results; and Section~\ref{sec:conclusion} concludes with implications and future directions.

\section{Research Background}
\label{sec:background}

The proposed HOVE framework is related to three parts of prior research: image-based building energy assessment, computer-vision extraction of facade and building attributes, and VLMs for built-environment understanding. This section reviews each in turn and identify the research gap that the HOVE framework addresses.

\subsection{Image-Based Building Energy Assessment}
Image-based and remotely sensed data have increasingly been explored as scalable proxies for building energy assessment, particularly where conventional audit-based workflows remain costly and incomplete. 
EPC inspections in the UK rely on in-person property surveys and standardised calculation procedures that are slow and labour-intensive \citep{li2019epc, beis2020epc}.
Combined with the scale of the UK housing stock, over 21 million EPCs on the official register, and the policy of net-zero retrofit targets \citep{esfandi2024ukretrofit, abdulnaser2026costeffective}, there is a clear need for scalable screening tools that can complement formal inspection.

Early image-based studies showed that overhead imagery can be used to estimate residential building energy consumption by extracting image-derived building features and learning direct mappings to energy use \citep{streltsov2018automated,streltsov2020estimating}. More recent work has expanded the sensing scope from overhead views to multi-source urban data, combining street-view imagery, aerial imagery, building footprints, and land surface temperature observations to classify energy efficiency at the building level \citep{mayer2023estimating, mayer2023denmark}. Closely related work has shown that street-view imagery together with Geographic Information System (GIS) variables can support direct prediction of EPC ratings, wall ratings, and energy-use intensity \citep{liu2025enhancing, liu2024fuelpoverty}.

In parallel, image-derived envelope descriptors to support building energy modelling rather than predicting energy outcomes directly \citep{kontokosta2018ubem, ali2024ubem}. Automated extraction of Window-to-Wall Ratio (WWR) from street-view imagery has been demonstrated as a practical way to reduce manual data collection for urban daylighting and energy simulation workflows \citep{szczesniak2022method,yoo2026urban}, while image-based prediction of building age and floor area has been used to support stock modelling and energy-efficiency proxies \citep{huang2025image}.
Other urban environment tasks, such as residential estimation of carbon emissions from street-view imagery, have similarly demonstrated that visual urban cues encode information correlated with energy-related outcomes \citep{shi2024predicting}.

Across these studies, a pattern emerges: imagery is informative for visible morphological attributes (form, age, opening ratio, contextual surroundings), but less reliable for latent thermal properties that are not visually explicit \citep{mayer2023estimating, liu2025enhancing, huang2025image}. The broader literature accordingly suggests that image-based energy assessment is most useful when treated as a screening or inference layer rather than as a substitute for audit-grade modelling. 

\subsection{Computer-Vision Extraction of Facade and Building Attributes}

Substantial computer-vision research has focused on extracting building semantics from images \citep{pan2022enriching}. Street-view classification has been applied to building function and type, either alone or jointly with aerial data, showing that facade appearance contains discriminative cues complementary to roof-view information \citep{hoffmann2019model, fang2025integrating}. Deep learning has been used to infer building age from Google Street View images, motivated partly by the role of age as a proxy for construction technology and thermal performance in urban building energy modelling \citep{li2018estimating, li2025deep}. Transfer learning from pretrained backbones has become the default starting point for these tasks, allowing strong performance even with building-specific data \citep{wang2026automating}.

A second direction targets envelope and facade attributes directly relevant to performance analysis and urban stock characterisation: exterior materials \citep{wang2024automated, chen2024mapping}, facade colour \citep{zhang2021development}, facade opening layouts \citep{yoo2026urban,wang2024automatic}, floor count and exposure proxies \citep{iannelli2017extensive}, and structural type recognition from street-view imagery \citep{wang2025street, yu2019citybim}. Image-based classification of building types and materials has also been used in disaster resilience and stock characterisation contexts \citep{lomio2018bimclassification}. Recent review work confirms that the AI applications for facades now span architectural, environmental, and structural dimensions, with rapid growth in deep learning and computer-vision methods for semantic extraction, segmentation, classification, and generation \citep{duran2025review,brilakis_pan_borrmann_mayer_rhein_vos_pettinato_wagner_2019}.

Despite this breadth, most existing pipelines optimise accuracy in object detection one attribute at a time, treating each detection task as an independent supervised problem \citep{duran2025review}. This formulation has two limitations relevant to building energy assessment. First, it does not explicitly model the different observability of attributes from a single facade view: some attributes are visible directly, others only partially, and some are not visible at all. Therefore, it provides no mechanism for weighting attributes by their visual reliability. Second, it treats attribute extraction as a final goal rather than as an intermediate step in a downstream prediction such as EPC classification. 

\subsection{Vision-language models for built-environment understanding}

The emergence of vision-language models VLMs and multimodal large language models has created a new paradigm for built-environment image interpretation. 
Unlike conventional single-task classifiers, VLMs can align visual evidence with flexible textual prompts, enabling zero-shot or low-shot semantic inference, structured description, and open-ended querying over urban imagery \citep{laurenccon2024building}. Recent applications include built-environment auditing from street-view imagery with strong agreement to conventional virtual-audit pipelines \citep{jang2025multimodal}, prompt-driven urban analytics \citep{peng2025vlm}, and multi-view building characterisation combining street-view and satellite imagery \citep{li2026buildingmultiview, wang2026cityvlm}.

VLM applications in related domains have grown rapidly. Construction-site hazard identification has been addressed with both prompt-engineered and fine-tuned VLMs \citep{chen2025chatch, wang2025multimodal}, domain-adapted multimodal large language models have been integrated with BIM data for spatial reasoning and safety inspection \citep{zhao2024autorepo, wu2026vsbim}, and uncertainty-aware predictive frameworks have been proposed for infrastructure damage assessment \citep{infrastructure2025damage}. These works demonstrate that VLMs carry useful prior knowledge for engineering applications, but they also highlight that direct VLM prediction is often unreliable, requiring domain-specific adaptation, structured prompting, or integration with conventional supervised pipelines.

In the energy domain specifically, zero-shot VLMs have been tested for estimating attributes related to building energy efficiency from street-view images and have shown worse results compared with supervised learning baselines \citep{doi:10.1061/9780784486443.029}. Related work on zero-shot building attribute extraction has shown that large-scale VLMs can reduce reliance on manual annotation in workflows of attribute recognition \citep{zhang2024zeroshot}. Both works show that VLMs carry useful prior knowledge about building appearance, but neither integrates VLM-derived semantic attributes with trainable visual features in a reliability-aware predictive framework.

\subsection{Research gap}
In summary, the literature suggests three unresolved issues. First, image-based building-energy studies have shown that street-view and aerial imagery contain useful predictive signals, but they do not fully address the mismatch between what is visually observable and what energy assessment actually requires. Second, AI-based facade analysis has made strong progress in extracting visible attributes such as function, material, colour, and age, yet these studies rarely process these attributes jointly or distinguish explicitly between directly observable, partially observable, and non-observable attributes. Third, emerging VLM studies offer more flexible semantic reasoning over building imagery, but current approaches mainly focus on zero-shot auditing or attribute extraction, rather than fusing VLM-derived semantics with trainable visual encoders under an observability-aware mechanism for downstream energy-efficiency prediction. 

The proposed HOVE framework is proposed to target these issues. It fuses supervised visual features with VLM-extracted semantic attributes through an observability-aware gating mechanism that weights each attribute by its physical visibility from the facade, and it produces both fine-grained and coarse-resolution predictions through a hierarchical dual-head classifier coupled by a KL-divergence consistency loss. This addresses what this paper terms the observability bottleneck, the limitation of image-only building energy assessment, not by attempting to overcome it, but by engaging with it directly through the framework design.

 \section{Methodology}
\label{sec:method}

This paper proposes HOVE (Hierarchical Observability-aware Vision-language fusion with visual Encoding), a modular framework for predicting building energy-related attributes from street-level facade imagery. In this paper, four prediction targets are addressed at two label resolutions. The targets are three component-level ratings (walls, windows, roof) and the overall EPC band. 
For component-level ratings, the fine-label setting follows the five-class definition used in RdSAP \citep{uksap} (Very Good, Good, Average, Poor, Very Poor). This paper additionally defines a coarse-label setting that groups these into three classes (Good, Average, Poor) to enable a more stable evaluation target and support rough estimation for EPC reporting. For the overall EPC band, the fine-label setting has the standard seven classes (A–G), collapsed to three coarse classes (Efficient: A–C, Typical: D, Inefficient: E–G). 
The class boundaries follow two standards that apply to the English stock. Band C is the minimum that privately rented homes must reach by October 2030, and band E is the minimum in force \citep{desnz2026prs}. Efficient holds the bands that meet the coming standard, Inefficient the bands at or below the current one, and Typical the band between them. The Inefficient class matches the inefficient class of previous work \citep{mayer2023estimating}, which splits the bands into A to D and E to G, and Section~\ref{sec:exp-methods} reports that binary result for comparison. Another study also uses three classes but splits them on the other side of band C, into A to B, C, and D to G \citep{liu2025enhancing}.

The motivation here is that street-level imagery provides only a partial view of the physical attributes that determine building energy performance. Walls, windows, roofs, and overall EPC ratings depend on a mixture of directly visible attributes (e.g., glazing type, property type), partially visible attributes (e.g., construction era inferred from style), and hidden attributes (e.g., wall insulation type, loft insulation depth).
A direct image-to-label model must therefore infer related cues from incomplete evidence, while a direct vision-language predictor often produces unstable end-to-end judgments.
HOVE addresses this by decomposing the task into two coordinated stages: a) semantic facade interpretation that produces a structured set of attribute estimates, and b) observability-aware hierarchical prediction that fuses these estimates with visual features.

\subsection{Architecture Overview}
\label{sec:method-overview}

\begin{figure}[H]
\centering
\includegraphics[width=\textwidth]{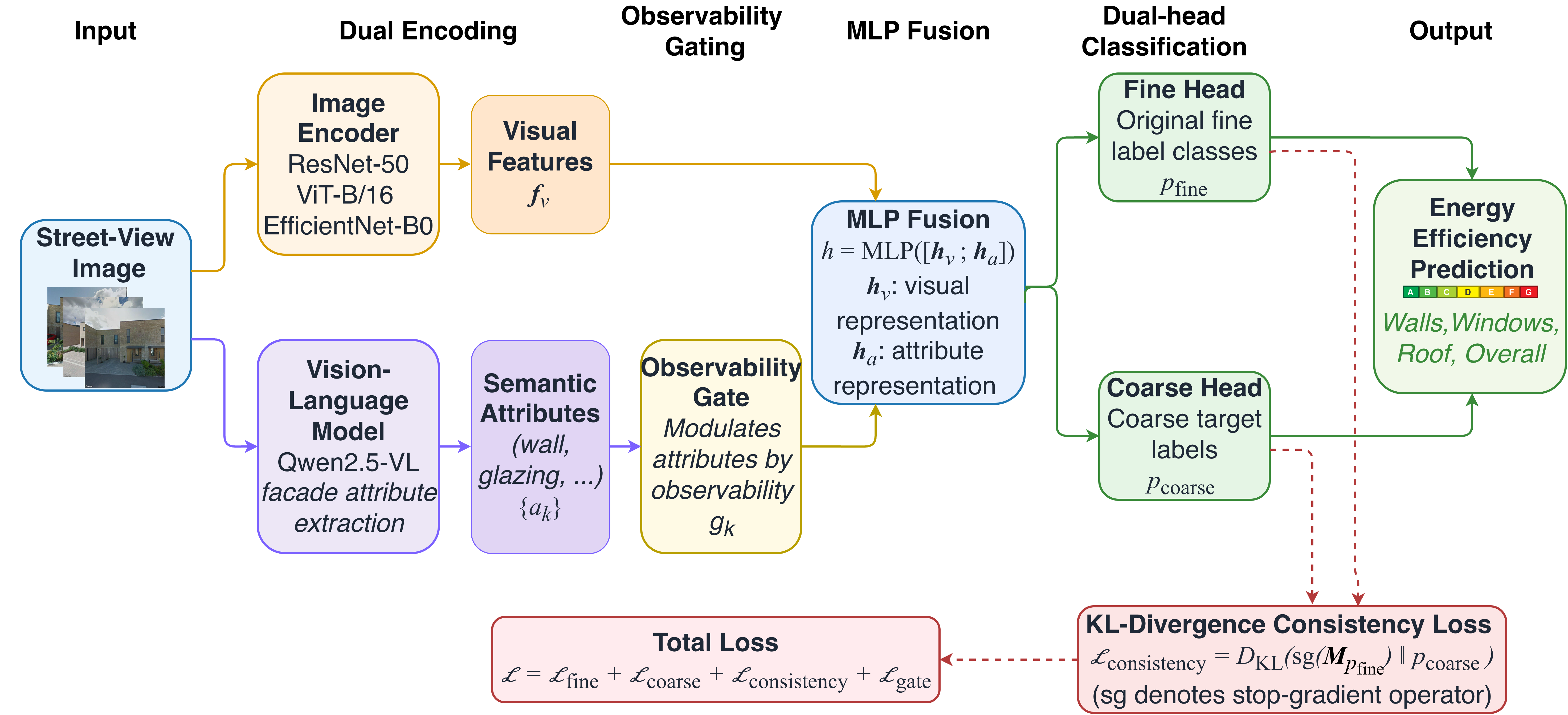}
\caption{Overview of the HOVE architecture. The visual encoder produces image features; the vision-language model extracts structured semantic attributes, which are modulated by observability-aware gates. The fused representation feeds dual classification heads for fine-grained and coarse labels, coupled by a KL-divergence consistency loss during training.}
\label{fig:architecture}
\end{figure}

HOVE has five modules, illustrated in Figure~\ref{fig:architecture}: (1) a visual encoder, (2) an attribute encoder driven by a VLM, (3) an observability-aware gating module, (4) an MLP fusion network, and (5) a hierarchical dual-head classifier coupled by a KL-divergence consistency loss.

Given an input facade image $I$, a visual backbone extracts a global visual representation $f_v \in \mathbb{R}^{d_v}$, while a VLM produces a structured set of semantic attributes $a = \{(a_k, m_k)\}_{k=1}^{K}$, where $a_k$ is the predicted value of attribute $k$ and $m_k$ is a binary missingness indicator. The structured attributes are encoded into attribute embeddings $\{\mathbf{e}_k\}$, modulated by observability gates $g_k \in [0,1]$, and aggregated into a gated semantic representation. The gated semantic representation is fused with the visual representation to produce a joint representation $h$, which feeds two parallel classification heads: a fine head producing $p_{\text{fine}}$ and a coarse head producing $p_{\text{coarse}}$. The two heads are coupled during training by a KL-divergence consistency loss that aligns them with a deterministic fine-to-coarse mapping.

\subsection{Visual and attribute encoder}
\label{sec:method-visual}

The visual encoder $f_v(I) \in \mathbb{R}^{d_v}$ extracts a global feature vector from the facade image. This paper evaluates three pretrained backbones: ResNet-50 \citep{he2016deep} ($d_v = 2048$), ViT-B/16 \citep{dosovitskiy2021vit} ($d_v = 768$), and EfficientNet-B0 \citep{tan2019efficientnet} ($d_v = 1280$). Images are resized to $224 \times 224$ with standard ImageNet normalisation. A visual projection layer then maps the encoder output to a common hidden dimension $d_h = 256$:
\begin{equation}
    \mathbf{h}_v = \text{GELU}\big(\text{LayerNorm}(\mathbf{W}_v f_v(I) + \mathbf{b}_v)\big)
\end{equation}
This standardises representations across backbones and produces a compact visual embedding suitable for fusion with the semantic branch. The visual encoder can be frozen or fully fine-tuned.

The attribute encoder converts the raw facade image into an interpretable semantic description by querying a VLM (Qwen2.5-VL-7B \citep{bai2025qwen25vltechnicalreport} in the experiments) with a structured prompt. 
Qwen2.5-VL-7B is an open-weight seven-billion-parameter VLM that can be run locally on a single GPU. This choice reflects a deliberate preference for VLMs that enable reproducible and scalable local deployment without recurring API costs, while avoiding the need to send images to third-party services or rely on commercial models whose availability, parameters, and behaviour may change over time.
The HOVE architecture is, however, agnostic to the specific VLM backbone: any model producing structured attribute predictions could be substituted.

Rather than predicting the final energy label directly, the VLM is instructed to estimate physically meaningful facade attributes that contribute to building energy performance, listed in Table~\ref{tab:observability}. The eight attributes are in three categories: directly visible properties (property type, solar Photovoltaics (PV), solar thermal), partially visible properties whose value is suggested by facade appearance (wall type, glazing type, glazed area, construction age), and weakly visible properties (wall insulation). The VLM is explicitly instructed to return \texttt{null} whenever a cue is not visible or cannot be reasonably inferred, producing both an attribute value $a_k$ and a missingness flag $m_k$ for each attribute.
All eight attributes are extracted in one call per image with a fixed prompt, greedy decoding, and no repetition, and the output is parsed into the schema with any missing or non-schema value mapped to null. The complete prompt, the schema with its allowed values, the image handling, the decoding settings, the parser, an audit of the raw outputs, and a repeat study are given in \ref{app:extraction}.

Each attribute $a_k$ is then encoded according to its type. Categorical attributes (e.g., wall type, glazing type, construction age band) are mapped to embeddings in $\mathbb{R}^{d_a}$ ($d_a = 32$) through a learned embedding layer. Numeric attributes are projected through a linear layer from a two-dimensional input comprising the normalised value and the missingness indicator. Boolean attributes (solar PV, solar thermal) are treated as two-class categorical. The resulting attribute embeddings $\mathbf{e}_1, \dots, \mathbf{e}_K \in \mathbb{R}^{d_a}$ form the semantic representation passed to the observability gate.

For each prediction target, HOVE uses only a target-relevant subset of attributes, summarized in Table~\ref{tab:target_attrs}. This target-specific selection prevents irrelevant attributes from the fusion process.

\begin{table}[H]
\centering
\caption{Target-specific attributes used by HOVE}
\label{tab:target_attrs}
\begin{tabular}{lp{0.8\linewidth}}
\hline
Target & Selected attributes \\
\hline
Walls   & wall type, wall insulation, construction age, glazing type \\
Windows & glazing type, glazed area, construction age, property type \\
Roof    & construction age, property type, solar PV, solar thermal \\
Overall & wall type, wall insulation, construction age, glazing type, solar PV, property type \\
\hline
\end{tabular}
\end{table}

\subsection{Observability-Aware Gating}
\label{sec:method-gate}

In the proposed HOVE approach, not all VLM-extracted attributes are considered equally reliable. Facade attributes are different in how visible they are from street view images. Some are directly visible from almost any view (e.g., property type), some are partially visible but can be inferred from architectural cues (e.g., wall type from brickwork, construction age from architectural style), and some are weakly visible or hidden behind the building envelope (e.g., wall insulation type). To reflect this, each attribute embedding $\mathbf{e}_k$ is weighted by a gate $g_k \in [0,1]$ before aggregation:

\begin{equation}
    \mathbf{h}_a = \frac{1}{K} \sum_{k=1}^{K} g_k \cdot \mathbf{e}_k
\end{equation}

The gate uses observability weights $w_k \in [0,1]$ as priors, which represent the expected visibility of each attribute in a street-view image. The values in Table~\ref{tab:observability} were assigned by the author after discussion with an expert in building life-cycle assessment, by placing each attribute in one of four observability classes, directly visible ($w = 1.00$), directly visible if present ($w = 0.80$), partially visible ($w = 0.65$ to $0.75$), and weakly visible ($w = 0.25$), according to whether the attribute can be read from the facade itself. They were not generated from a panel of raters, and they should be read as a declared design input rather than a measured quantity. 

\begin{table}[H]
\centering
\caption{Expert-defined observability weights for building attributes used by HOVE. Weights reflect the expected visibility of each attribute from a street-level facade photograph and serve as priors for the observability gate.}
\label{tab:observability}
\begin{tabular}{llc}
\hline
Attribute & Observability class & Weight $w_k$ \\
\hline
Property type    & Directly visible              & 1.00 \\
Wall type        & Partially visible             & 0.75 \\
Glazing type     & Partially visible             & 0.75 \\
Glazed area      & Partially visible             & 0.70 \\
Construction age & Partially visible             & 0.65 \\
Wall insulation  & Weakly visible                & 0.25 \\
Solar Photovoltaics   & Directly visible (if present) & 0.80 \\
Solar thermal    & Directly visible (if present) & 0.80 \\
\hline
\end{tabular}
\end{table}

These priors $w_k$ are then provided as inputs to a gating MLP and used as a regularization target, producing instance-specific learned gates:
\begin{equation}
    g_k = \sigma\big(\text{MLP}_g\big([\mathbf{e}_k;\; \mathbf{h}_v;\; w_k;\; m_k]\big)\big)
\end{equation}
where $\mathbf{e}_k$ is the attribute embedding, $\mathbf{h}_v$ is the projected visual representation, $w_k$ is the expert prior, and $m_k$ is the missingness signal. The MLP $\text{MLP}_g$ has a single hidden layer with GELU activation. Conditioning on the prior, the current image, and the attribute estimate is intended to let the gate adapt to the individual image, for instance by down-weighting a normally observable attribute when the image is ambiguous or by closing the gate when the attribute is missing. 

Subsequently, the gated semantic representation $\mathbf{h}_a$ and the projected visual representation $\mathbf{h}_v$ are concatenated and passed through a two-layer MLP to produce the joint representation $h$:
\begin{equation}
    h = \text{MLP}_{\text{fuse}}\big([\mathbf{h}_v;\; \mathbf{h}_a]\big) \in \mathbb{R}^{d_h}
\end{equation}
Each layer applies a linear transformation, layer normalisation, GELU activation, and dropout ($p = 0.3$). This joint representation is shared between the two classification heads.

\subsection{Hierarchical Dual-Head Classification}
\label{sec:method-heads}

The output in energy assessment is hierarchical, and fine labels map deterministically to coarse labels through a known aggregation. Let $\mathcal{Y}^{\text{fine}}$ and $\mathcal{Y}^{\text{coarse}}$ denote the fine and coarse label sets respectively. HOVE explicitly models this hierarchy through two prediction heads trained jointly:
\begin{align}
    \hat{\mathbf{y}}^{\text{fine}}   &= \mathbf{W}_f h + \mathbf{b}_f \\
    \hat{\mathbf{y}}^{\text{coarse}} &= \mathbf{W}_c h + \mathbf{b}_c
\end{align}
where $\mathbf{W}_f \in \mathbb{R}^{|\mathcal{Y}^{\text{fine}}| \times d_h}$ and $\mathbf{W}_c \in \mathbb{R}^{|\mathcal{Y}^{\text{coarse}}| \times d_h}$ are learnable weight matrices and $\mathbf{b}_f, \mathbf{b}_c$ are learnable bias vectors.  The output logits $\hat{\mathbf{y}}^{\text{fine}}$ and $\hat{\mathbf{y}}^{\text{coarse}}$ are the unnormalised class scores produced by each head, converted to probability distributions via softmax $p_{\text{fine}} = \text{softmax}(\hat{\mathbf{y}}^{\text{fine}})$ and $p_{\text{coarse}} = \text{softmax}(\hat{\mathbf{y}}^{\text{coarse}})$.

To couple the two heads, this paper defines a deterministic fine-to-coarse mapping matrix $\mathbf{M} \in \{0,1\}^{|\mathcal{Y}^{\text{coarse}}| \times |\mathcal{Y}^{\text{fine}}|}$, where $\mathbf{M}_{j,i} = 1$ if fine class $i$ maps to coarse class $j$ and $0$ otherwise. 
Since each fine class maps to exactly one coarse class, multiplying $\mathbf{M}$ by the fine-head probability vector aggregates fine probabilities within each coarse group, yielding a projected coarse distribution $\mathbf{M}\, p_{\text{fine}}$.
The consistency loss minimises the Kullback--Leibler (KL) divergence $D_{\text{KL}}(\cdot \| \cdot)$ between this projection and the coarse head's own output:

\begin{equation}
    \mathcal{L}_{\text{consistency}} = D_{\text{KL}}\big(\,\text{sg}(\mathbf{M}\, p_{\text{fine}}) \;\big\|\; p_{\text{coarse}}\,\big).
\end{equation}

where $\text{sg}(\cdot)$ denotes a stop-gradient operator that treats its argument as a fixed constant during backpropagation. This means the projected fine-head distribution is treated as a fixed target for the consistency term, so gradients from this loss update the coarse head but do not flow back into the fine head.
The loss is minimised when the coarse head's distribution agrees with the aggregated fine-head distribution. It enters the total loss as a weighted penalty (Section~\ref{sec:method-training}) rather than as a constraint, so agreement between the heads is a property of the trained model and not a guarantee. This dual-head design lets the model preserve both detailed and coarse classification ability and produces both outputs from a single trained model.

Without the consistency term, the two heads are independent linear classifiers on the same fused representation $h$, each trained on its own labels. The KL term is directed from the fine head to the coarse head because the fine head carries the finer-grained evidence. HOVE keeps a separate coarse head because it is supervised directly on the coarse labels with class weights computed over the coarse classes, so it optimises the coarse decision. Section~\ref{sec:exp-ablation} compares the two decoders on the same trained models and measures how the consistency loss changes.

\subsection{Loss Function}
\label{sec:method-training}

HOVE is trained end-to-end by minimising a total loss $\mathcal{L}$ that combines four components:
\begin{equation}
    \mathcal{L} = \lambda_{\text{fine}}\mathcal{L}_{\text{fine}} + \lambda_{\text{coarse}}\mathcal{L}_{\text{coarse}} + \lambda_1 \mathcal{L}_{\text{consistency}} + \lambda_2 \mathcal{L}_{\text{gate}}
    \label{eq:total_loss}
\end{equation}
Each component supervises a different aspect of the architecture: $\mathcal{L}_{\text{fine}}$ and $\mathcal{L}_{\text{coarse}}$ are classification losses for the fine and coarse output heads, $\mathcal{L}_{\text{consistency}}$ is for the abovementioined KL divergence, and $\mathcal{L}_{\text{gate}}$ regularises the learned observability gates. The non-negative scalars $\lambda_\text{coarse}, \lambda_\text{fine} \in \mathbb{R}_{\geq 0}$ are the contribution weights of coarse and fine predictions, $\lambda_1, \lambda_2 \in \mathbb{R}_{\geq 0}$ are hyperparameters controlling the relative contribution of the consistency and gating terms. Setting $\lambda_1 = 0$ disables hierarchical consistency, and setting $\lambda_2 = 0$ leaves the gate unregularised. 
The coarse head is the primary output for inspection triage, so its classification loss carries full weight, $\lambda_{\text{coarse}} = 1.0$, and the fine loss is down-weighted to $\lambda_{\text{fine}} = 0.6$ so that the finer and noisier labels do not dominate the shared representation. This is a design choice rather than a tuned value.

The fine and coarse classification losses are weighted cross-entropy:
\begin{equation}
    \mathcal{L}_{\text{fine}}   = \text{CE}_w(\hat{\mathbf{y}}^{\text{fine}}, y^{\text{fine}}), \quad \mathcal{L}_{\text{coarse}} = \text{CE}_w(\hat{\mathbf{y}}^{\text{coarse}}, y^{\text{coarse}}),
\end{equation}
where $\hat{\mathbf{y}}^{\text{fine}}$ and $\hat{\mathbf{y}}^{\text{coarse}}$ are the unnormalised logit vectors produced by the fine and coarse heads (Section~\ref{sec:method-heads}), and $y^{\text{fine}} \in \mathcal{Y}^{\text{fine}}$, $y^{\text{coarse}} \in \mathcal{Y}^{\text{coarse}}$ are the corresponding ground-truth class indices. The weighted cross-entropy $\text{CE}_w$ is defined, for a logit vector $\hat{\mathbf{y}}$ and ground-truth class $y$, as
\begin{equation}
    \text{CE}_w(\hat{\mathbf{y}}, y) = -\,\alpha_y \log p_y, \qquad p_y = \frac{\exp(\hat{y}_y)}{\sum_{i} \exp(\hat{y}_i)},
\end{equation}
where $p_y$ is the predicted probability of the true class $y$ and $\alpha_y$ is an inverse-frequency class weight given by $\alpha_y \propto 1 / n_y$, with $n_y$ the number of training samples in class $y$. Inverse-frequency weighting compensates for the substantial class imbalance in the EPC distribution, where some energy-performance classes are far more common than others. 

The hierarchical consistency loss $\mathcal{L}_{\text{consistency}}$ was defined in Section~\ref{sec:method-heads} as the KL divergence between the coarse head's predicted distribution and the fine-head aggregated distribution.

The gate regularisation loss $\mathcal{L}_{\text{gate}}$ applies only when learned gates are used (Section~\ref{sec:method-gate}). It encourages each learned gate value to remain close to its corresponding expert observability prior:
\begin{equation}
    \mathcal{L}_{\text{gate}} = \frac{1}{K} \sum_{k=1}^{K} (g_k - w_k)^2,
\end{equation}
where $K$ is the number of attributes used for the current prediction target, $g_k \in [0,1]$ is the learned gate value for attribute $k$, and $w_k \in [0,1]$ is the expert-defined observability weight from Table~\ref{tab:observability}. The factor $1/K$ averages the squared deviations across attributes so that the regulariser scales consistently when the attribute set size varies between targets. This regulariser is used to anchor the learned gates in domain knowledge by making sure that highly visible attributes, such as property type, retain substantial weight by default and that weakly visible attributes, such as wall insulation, are not assigned implausibly high weights through the learning process. 

This paper sets $\lambda_1 = 0.3$ and $\lambda_2 = 0.05$ for the full HOVE variants. For ablations that remove a component, the corresponding weight is set to zero: $\lambda_1 = 0$ disables the hierarchical consistency loss, and $\lambda_2 = 0$ disables the gate regularisation loss. The classification losses are weighted by $0.6$ for the fine head and $1.0$ for the coarse head. The model is trained with AdamW \citep{loshchilov2019decoupledweightdecayregularization} using the learning rate of $10^{-4}$ for the fusion and classification layers, and $10^{-5}$ for the visual encoder when it is unfrozen, with weight decay $10^{-4}$ and batch size 4. Training runs for up to 50 epochs, with early stopping after 10 epochs without improvement in validation coarse macro-F1.

\section{Experiments and Results}
\label{sec:experiments-results}

This section evaluates the results of the proposed HOVE framework for estimating building energy-related attributes from street-level facade imagery. The experiments are designed to show HOVE's performance against several baselines to answer three questions: a) whether visual-only supervised models are sufficient for this task, b) whether direct prediction with a VLM is a competitive alternative, and c) whether HOVE outperforms both families of baselines. In addition, an ablation study that shows how each component of HOVE contributes to its overall performance is also included. 

\subsection{Dataset}
\label{sec:exp-dataset}

\begin{figure}[H]
\centering
\includegraphics[width=0.24\textwidth]{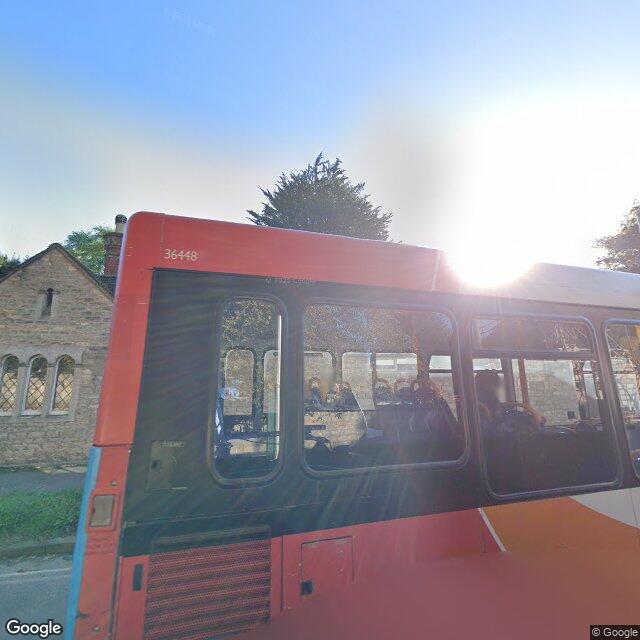}
\includegraphics[width=0.24\textwidth]{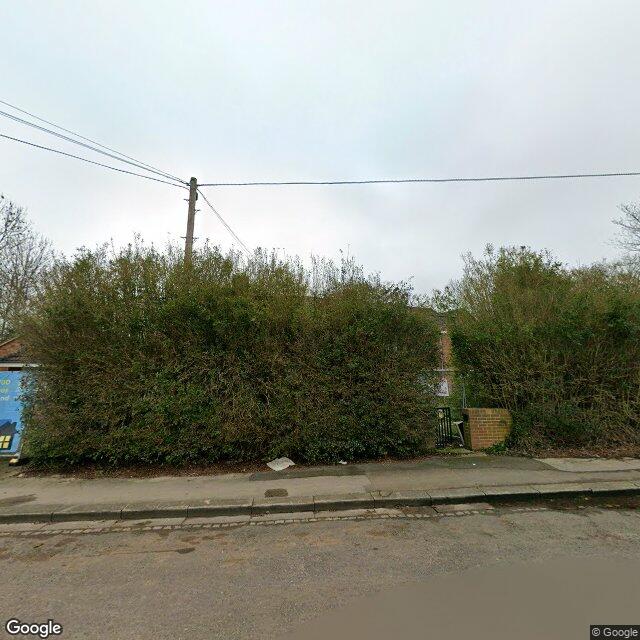}
\caption{Examples of Street View images removed during preprocessing. In both, the facade is largely hidden by trees or cars.}
\label{fig:removed}
\end{figure}

This paper evaluates on a combined multi-city dataset constructed from three UK cities: Cambridge, Oxford, and York. Street View images are retrieved using the Google Street View Static API at $640 \times 640$ resolution \citep{googlestreet}, geocoded from EPC register addresses. With pre-processing steps including removing duplicated images (different addresses referring to the same image), this study removes images where buildings are highly occluded by objects like trees or vehicles, and filter out images taken exceeding the two-year window of the EPC records, and single images containing multiple buildings. 
Figure~\ref{fig:removed} shows examples of images removed at this stage.
 
In the dataset preparation process, images were captured within two years either side of the inspection they are matched to. The absolute gap has a median of 387 days, and the image predates the inspection for 61\% of buildings (35\% by more than a year and 26\% by up to a year) and postdates it for 39\% (21\% by up to a year and 18\% by more than a year). 
The resulting dataset contains 3,912 geocoded street-level building images, including 803 buildings from Cambridge, 1,014 from Oxford, and 2,095 from York. For the main experiments, the data are split at the building level into 2,544 training (65\%), 585 validation (15\%), and 783 test (20\%) samples by stratified random sampling. Buildings are grouped by city and wall-efficiency label, and each group is sampled at random into the three sets in these proportions. The split is not grouped by postcode, street, or neighbourhood. As adjacent dwellings often share construction period and style, such a split may overstate how well a model generalises to buildings it has not seen. This paper therefore evaluates HOVE under a leave-one-city-out protocol, in which no building from the test city, and hence no street or neighbourhood of any test building, is available during training.

Table~\ref{tab:composition} gives the composition of the dataset from the EPC records. Bungalows, maisonettes, and the individual age bands after 1967 are thinly represented. Rural dwellings are absent, since all three cities are urban, and high-rise flats cannot be identified either. %
 
\begin{table}[H]
\centering
\caption{Composition of the dataset by property type, built form, and construction period, from the EPC records of the 3,912 buildings.}
\label{tab:composition}
\resizebox{0.6\textwidth}{!}{%
\begin{tabular}{lrr}
\toprule
Group & Buildings & Share (\%) \\
\midrule
\multicolumn{3}{l}{\textit{Property type}} \\
House & 2,430 & 62.1 \\
Bungalow & 289 & 7.4 \\
Flat or maisonette & 1,192 & 30.5 \\
Park home & 1 & 0.0 \\
\midrule
\multicolumn{3}{l}{\textit{Built form}} \\
Terraced (mid or end) & 1,712 & 43.8 \\
Semi-detached & 1,244 & 31.8 \\
Detached & 620 & 15.8 \\
Not recorded & 336 & 8.6 \\
\midrule
\multicolumn{3}{l}{\textit{Construction period (EPC age band)}} \\
Before 1930 & 1,018 & 26.0 \\
1930 to 1966 & 1,017 & 26.0 \\
1967 to 1982 & 534 & 13.7 \\
1983 to 1995 & 453 & 11.6 \\
1996 to 2006 & 457 & 11.7 \\
2007 onwards & 388 & 9.9 \\
Not recorded & 45 & 1.2 \\
\bottomrule
\end{tabular}
}
\end{table}

Four energy-related prediction targets are considered: wall energy efficiency, window energy efficiency, roof energy efficiency, and current energy rating. Each task is evaluated at two label resolutions: fine and coarse labels. In fine label prediction, for walls, windows, and roof energy efficiency, five category levels from the EPC record are evaluated, including Very Good, Good, Average, Very Poor, and Poor. For the overall energy rating, seven levels (A to G) are from the EPC record. In the coarse label setup, fine classes are grouped into broader categories, with walls, windows, and roof energy efficiency into three classes (Very Good and Good as Good, Average staying as Average, Very Poor and Poor as Poor), and overall energy rating into three classes (A, B, C to Efficient, D to Typical, E, F, G to Inefficient). It is noted that the roof task has fewer valid test samples than the other targets, as not all street view images capture the roof information. 

\begin{figure}[H]
\centering
\begin{subfigure}[t]{0.23\textwidth}
    \includegraphics[width=\linewidth]{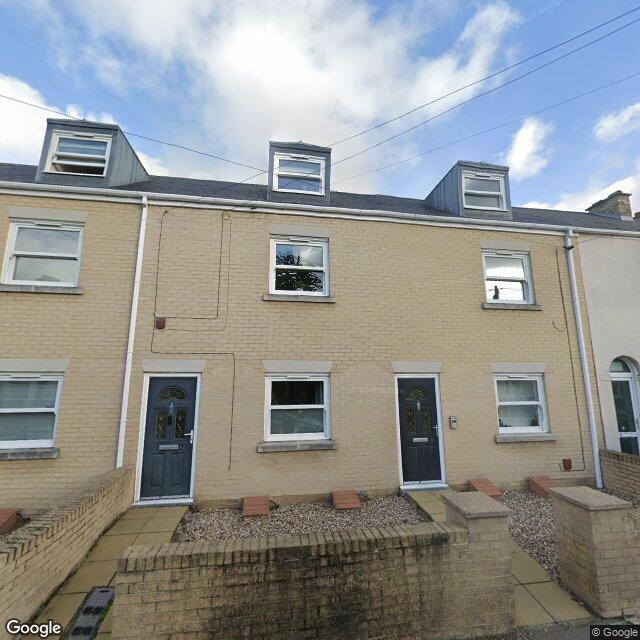}
    \caption*{\small Walls: Good \\ Windows: Good \\ Roof: Very Good \\ Overall: C}
\end{subfigure}\hfill
\begin{subfigure}[t]{0.23\textwidth}
    \includegraphics[width=\linewidth]{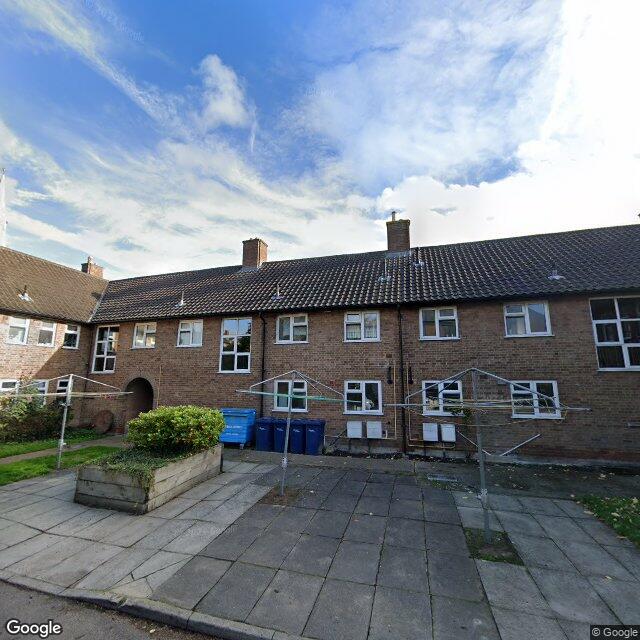}
    \caption*{\small Walls: Very Poor \\ Windows: Average \\ Roof: Good \\ Overall: E}
\end{subfigure}\hfill
\begin{subfigure}[t]{0.23\textwidth}
    \includegraphics[width=\linewidth]{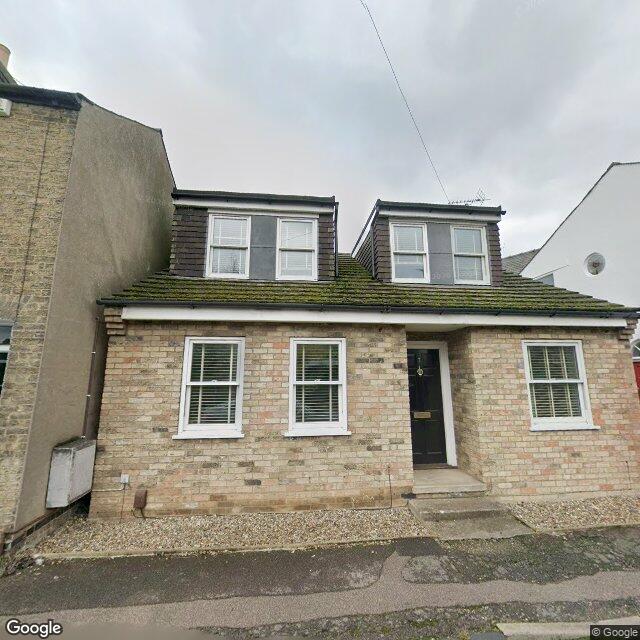}
    \caption*{\small Walls: Poor \\ Windows: Average \\ Roof: Very Poor \\ Overall: D}
\end{subfigure}\hfill
\begin{subfigure}[t]{0.23\textwidth}
    \includegraphics[width=\linewidth]{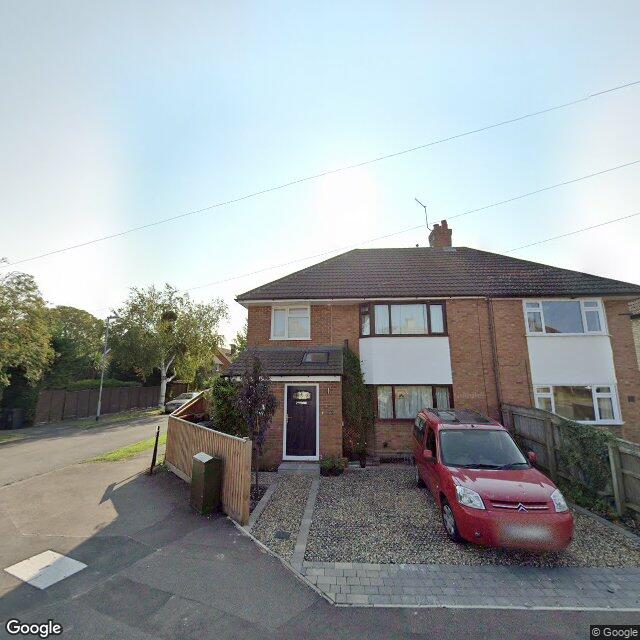}
    \caption*{\small Walls: Very Poor \\ Windows: Good \\ Roof: Average \\ Overall: C}
\end{subfigure}

\vspace{0.5em}

\begin{subfigure}[t]{0.23\textwidth}
    \includegraphics[width=\linewidth]{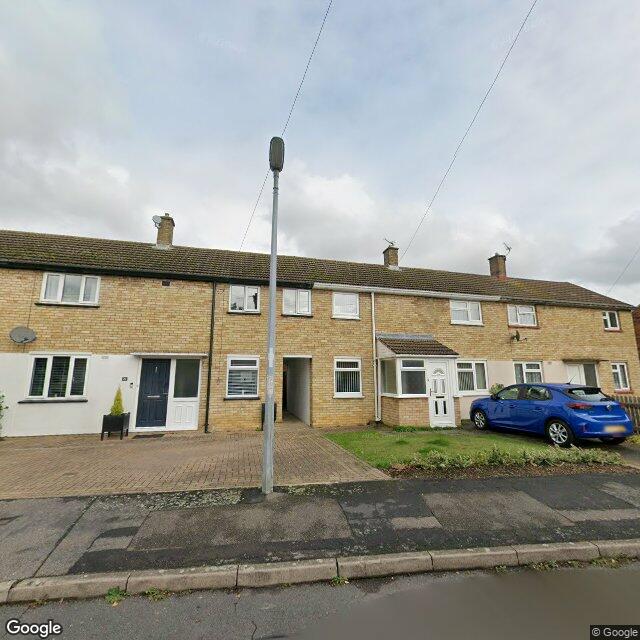}
    \caption*{\small Walls: Good \\ Windows: Average \\ Roof: Average \\ Overall: D}
\end{subfigure}\hfill
\begin{subfigure}[t]{0.23\textwidth}
    \includegraphics[width=\linewidth]{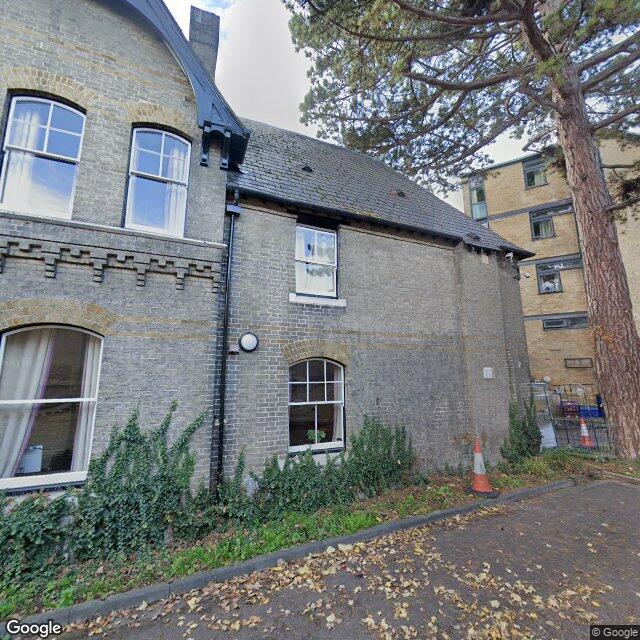}
    \caption*{\small Walls: Poor \\ Windows: Good \\ Roof: Very Good \\ Overall: D}
\end{subfigure}\hfill
\begin{subfigure}[t]{0.23\textwidth}
    \includegraphics[width=\linewidth]{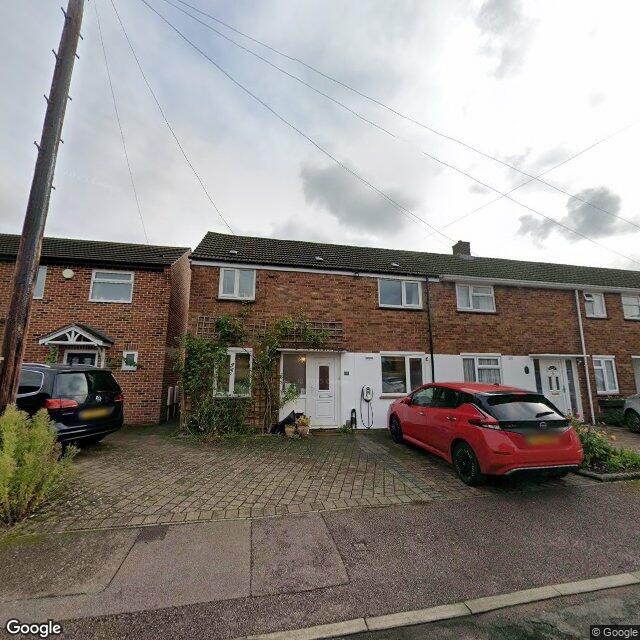}
    \caption*{\small Walls: Average \\ Windows: Average \\ Roof: Very Good \\ Overall: B}
\end{subfigure}\hfill
\begin{subfigure}[t]{0.23\textwidth}
    \includegraphics[width=\linewidth]{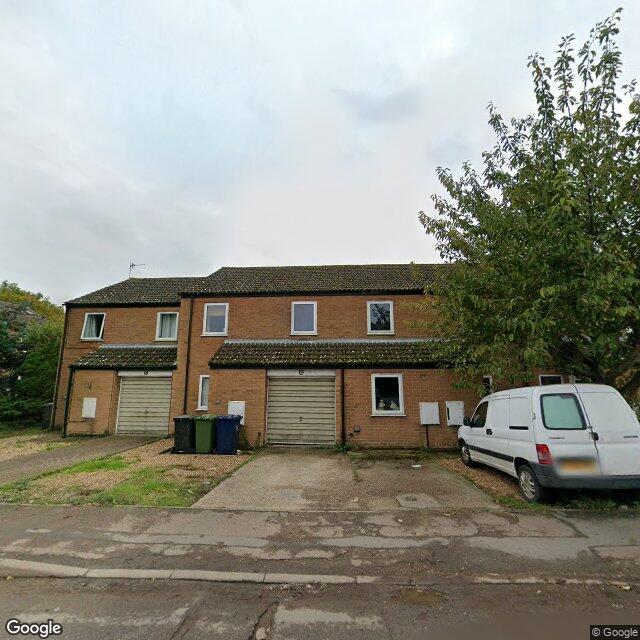}
    \caption*{\small Walls: Average \\ Windows: Good \\ Roof: Good \\ Overall: C}
\end{subfigure}
\caption{Representative facade images from the dataset, shown with their official EPC ground-truth labels for walls, windows, roof energy efficiency, and overall energy rating (Images: \textcopyright\ Google Street View, used under research terms). }
\label{fig:dataset-samples}
\end{figure}

Figure~\ref{fig:dataset-samples} shows eight representative facade images from the dataset, together with their EPC ground-truth labels for the four prediction targets. The examples span the label space, from highly efficient new dwellings to older and worse-performing properties. It can be seen that visible attributes such as glazing type, wall material, and property form are recoverable from the facade, whereas attributes that are important for the overall EPC band, such as wall insulation, cavity fill status, and loft insulation depth, hardly have reliable exterior cues. This motivates HOVE's observability-aware gating design, in which each VLM-extracted attribute is weighted according to how reliably it can be inferred from the facade alone.

\subsection{Results}
\label{sec:exp-methods}

This paper compares HOVE with two families of baselines: visual-only supervised models and VLM classifiers. To rigorously test whether HOVE's improvement is robust to architectural choice, this paper evaluates each method (where applicable) across three visual backbones: ResNet-50, ViT-B/16, and EfficientNet-B0.
The visual-only supervised baseline is an ImageNet-pretrained backbone (ResNet-50, ViT-B/16, or EfficientNet-B0) whose classification layer is replaced by a single linear layer over the target classes. Separate models are trained for the coarse and for the fine labels. The whole network is fine-tuned with AdamW at a single learning rate of $3 \times 10^{-5}$ under cosine annealing, with weight decay $10^{-4}$, batch size 4, inverse-frequency weighted cross-entropy.
The input preprocessing and augmentation are shared by every HOVE variant: a random $224 \times 224$ crop from a $256 \times 256$ resize, a random horizontal flip, and colour jitter (brightness and contrast $\pm 0.2$) during training. Training stops after 3 epochs without improvement in validation macro-F1 at the label resolution being trained.
Two baselines related to the VLM classifier are used: zero-shot and LoRA-tuned \citep{hu2021loralowrankadaptationlarge}. 
Zero-shot VLM uses Qwen2.5-VL-7B directly for classification without task-specific fine-tuning, while LoRA-tuned VLM uses LoRA adapters and then evaluates the adapted VLM as a direct classifier. 

Every supervised model, visual-only and HOVE on each backbone, is trained with 10 random seeds on the fixed split. Macro-averaged F1 on the test split is reported as mean $\pm$ standard deviation over seeds. The difference between HOVE and the same-backbone visual-only baseline is computed pairwise within each seed and reported with its 95\% confidence interval and a paired $t$-test. Per-target $p$-values, Wilcoxon signed-rank tests, and a paired bootstrap over test images, are given in \ref{app:paired}. Tables~\ref{tab:coarse-all} and~\ref{tab:fine-all} report the coarse and fine label resolutions.

Table~\ref{tab:coarse-all} shows that HOVE improves the average coarse macro-F1 over the same-backbone visual-only baseline by 1.9 points with ResNet-50 (46.1\% against 44.2\%), 1.3 points with ViT-B/16 (45.0\% against 43.7\%), and 0.9 points with EfficientNet-B0 (44.5\% against 43.6\%), with $p < 0.05$ on each backbone and confidence intervals that exclude zero. The improvement over the LoRA-tuned VLM (39.5\%) is 5.1 to 6.6 points, and over the zero-shot VLM (20.2\%) is 24.3 to 25.8 points. At the per-target level, the gains are concentrated on walls, windows, and the overall band, where HOVE is ahead on every backbone and significantly so in seven of the nine cells. Roof is the exception. Its differences are small on the CNN backbones and negative on ViT-B/16, none of them significant, which is consistent with the roof being the target least often visible in a street-level view.

\begin{table}[H]
\centering
\caption{Coarse-label test performance across all three visual backbones, macro-F1 in \%, mean $\pm$ standard deviation over 10 training seeds. The zero-shot VLM uses greedy decoding and is deterministic, and the LoRA-tuned VLM is a single training run. Within each backbone group, HOVE is compared with the same-backbone visual-only baseline. The $\Delta$ row gives the paired difference over the 10 seeds with its 95\% confidence interval, a positive value favouring HOVE, and $^{*}$ marks $p < 0.05$ under a paired $t$-test, unadjusted for multiple comparisons. Bold marks the better of the pair.}
\label{tab:coarse-all}
\resizebox{\textwidth}{!}{%
\begin{tabular}{lrrrrc}
\toprule
\multirow{2}{*}{Method}  & \multicolumn{4}{c}{Per-target macro-F1 (\%)} & Average (\%) \\
\cmidrule{2-5}\cmidrule{6-6}
& Walls & Windows & Roof & Overall & F1 \\
\midrule
Qwen2.5-VL zero-shot & 19.8 & 28.6 & 15.0 & 17.6 & 20.2 \\
Qwen2.5-VL LoRA & 54.9 & 37.9 & 26.0 & 39.1 & 39.5 \\
\midrule
ResNet-50 & 56.9 $\pm$ 1.7 & 39.4 $\pm$ 1.4 & 38.2 $\pm$ 1.2 & 42.1 $\pm$ 1.6 & 44.2 $\pm$ 0.7 \\
HOVE (ResNet-50) & \textbf{59.5 $\pm$ 1.6} & \textbf{40.9 $\pm$ 1.4} & \textbf{39.1 $\pm$ 1.4}& \textbf{44.8 $\pm$ 1.2} & \textbf{46.1 $\pm$ 0.5} \\
\quad $\Delta$ HOVE $-$ visual-only & 2.6 [0.8, 4.4]$^{*}$ & 1.5 [0.3, 2.6]$^{*}$ & 0.9 [$-$0.7, 2.6] & 2.7 [1.0, 4.4]$^{*}$ & 1.9 [1.3, 2.5]$^{*}$ \\
\midrule
ViT-B/16 & 57.7 $\pm$ 1.0 & 38.7 $\pm$ 0.9 & \textbf{37.6 $\pm$ 1.7}& 40.6 $\pm$ 1.4 & 43.7 $\pm$ 0.6 \\
HOVE (ViT-B/16) & \textbf{60.0 $\pm$ 1.0} & \textbf{40.1 $\pm$ 1.1} & 36.6 $\pm$ 2.2 & \textbf{43.2 $\pm$ 2.3} & \textbf{45.0 $\pm$ 1.1} \\
\quad $\Delta$ HOVE $-$ visual-only & 2.3 [1.3, 3.2]$^{*}$ & 1.4 [0.1, 2.7]$^{*}$ & $-$1.0 [$-$3.5, 1.5] & 2.5 [0.6, 4.4]$^{*}$ & 1.3 [0.2, 2.4]$^{*}$ \\
\midrule
EfficientNet-B0 & 56.3 $\pm$ 0.9 & 38.7 $\pm$ 1.5 & 38.5 $\pm$ 1.8 & 41.0 $\pm$ 0.8 & 43.6 $\pm$ 0.6 \\
HOVE (EfficientNet-B0) & \textbf{56.9 $\pm$ 1.2} & \textbf{40.1 $\pm$ 1.4} & \textbf{39.6 $\pm$ 1.4} & \textbf{41.6 $\pm$ 1.2} & \textbf{44.5 $\pm$ 0.7} \\
\quad $\Delta$ HOVE $-$ visual-only & 0.7 [$-$0.5, 1.8] & 1.4 [0.7, 2.1]$^{*}$ & 1.0 [$-$0.7, 2.7] & 0.7 [$-$0.1, 1.4] & 0.9 [0.4, 1.5]$^{*}$ \\
\bottomrule
\end{tabular}%
}
\end{table}

Table~\ref{tab:fine-all} reports the corresponding fine-label results. Fine-label prediction is substantially more difficult than coarse prediction for every method, and the strongest configuration (HOVE with ResNet-50) reaches 30.0\% average fine macro-F1, with per-target values from 43.0\% on walls down to 22.2\% on the overall energy rating. HOVE improves over the same-backbone visual-only baseline by 1.1 points with ResNet-50, 1.8 points with ViT-B/16, and 0.9 points with EfficientNet-B0, with $p < 0.05$ on each backbone under the paired $t$-test. 
The margins over the LoRA-tuned VLM (25.5\%) and the zero-shot VLM (12.8\%) are 3.3 to 4.5 and 16.0 to 17.2 points. As at coarse resolution, the gains come from walls, which improve significantly on all three backbones, from windows, and from the overall band, while roof shows no consistent gain and is below the baseline on EfficientNet-B0.

\begin{table}[H]
\centering
\caption{Fine-label test performance across all three visual backbones, macro-F1 in \%, mean $\pm$ standard deviation over 10 training seeds. The two VLM baselines at the top do not depend on the visual encoder and are shared across backbone groups. The zero-shot VLM uses greedy decoding and is deterministic, and the LoRA-tuned VLM is a single training run. Within each backbone group, HOVE is compared with the same-backbone visual-only baseline. The $\Delta$ row gives the paired difference over the 10 seeds with its 95\% confidence interval, a positive value favouring HOVE, and $^{*}$ marks $p < 0.05$ under a paired $t$-test, unadjusted for multiple comparisons. Bold marks the better of the pair.}
\label{tab:fine-all}
\resizebox{\textwidth}{!}{%
\begin{tabular}{lrrrrc}
\toprule
\multirow{2}{*}{Method}  & \multicolumn{4}{c}{Per-target macro-F1 (\%)} & Average (\%) \\
\cmidrule{2-5}\cmidrule{6-6}
& Walls & Windows & Roof & Overall & F1 \\
\midrule
Qwen2.5-VL zero-shot & 14.8 & 15.7 & 11.2 & 9.3 & 12.8 \\
Qwen2.5-VL LoRA & 36.2 & 29.5 & 14.1 & 22.1 & 25.5 \\
\midrule
ResNet-50 & 40.9 $\pm$ 1.3 & 29.5 $\pm$ 1.7 & \textbf{23.7 $\pm$ 1.9} & 21.5 $\pm$ 0.9 & 28.9 $\pm$ 0.6 \\
HOVE (ResNet-50) & \textbf{43.0 $\pm$ 1.8} & \textbf{31.6 $\pm$ 3.1} & 23.2 $\pm$ 1.6 & \textbf{22.2 $\pm$ 1.2} & \textbf{30.0 $\pm$ 1.2} \\
\quad $\Delta$ HOVE $-$ visual-only & 2.1 [0.4, 3.8]$^{*}$ & 2.0 [$-$0.7, 4.8] & $-$0.5 [$-$1.8, 0.8] & 0.7 [0.1, 1.3]$^{*}$ & 1.1 [0.1, 2.0]$^{*}$ \\
\midrule
ViT-B/16 & 39.7 $\pm$ 3.0 & 30.1 $\pm$ 2.7 & 21.6 $\pm$ 1.9 & 19.5 $\pm$ 1.6 & 27.7 $\pm$ 1.4 \\
HOVE (ViT-B/16) & \textbf{42.1 $\pm$ 1.8} & \textbf{32.1 $\pm$ 1.4} & \textbf{23.2 $\pm$ 1.8} & \textbf{20.7 $\pm$ 1.3} & \textbf{29.5 $\pm$ 0.9} \\
\quad $\Delta$ HOVE $-$ visual-only & 2.3 [0.6, 4.1]$^{*}$ & 2.0 [$-$0.6, 4.7] & 1.6 [$-$0.6, 3.8] & 1.3 [0.0, 2.6] & 1.8 [0.6, 3.0]$^{*}$ \\
\midrule
EfficientNet-B0 & 39.6 $\pm$ 1.7 & 28.3 $\pm$ 1.8 & \textbf{24.0 $\pm$ 1.2} & 19.7 $\pm$ 0.8 & 27.9 $\pm$ 0.5 \\
HOVE (EfficientNet-B0) & \textbf{41.3 $\pm$ 1.4} & \textbf{30.9 $\pm$ 1.7} & 22.6 $\pm$ 1.1 & \textbf{20.4 $\pm$ 0.7} & \textbf{28.8 $\pm$ 0.8} \\
\quad $\Delta$ HOVE $-$ visual-only & 1.7 [0.4, 3.0]$^{*}$ & 2.6 [1.2, 4.0]$^{*}$ & $-$1.4 [$-$2.8, 0.0]$^{*}$ & 0.7 [0.1, 1.4]$^{*}$ & 0.9 [0.4, 1.4]$^{*}$ \\
\bottomrule
\end{tabular}%
}
\end{table}

\begin{figure}[H]
\centering
\newcommand{\predpanel}[6]{%
\begin{subfigure}[t]{0.48\textwidth}
\fbox{%
\begin{minipage}[t]{0.97\linewidth}
\centering
\textbf{#2} \\[1pt]
\includegraphics[width=0.95\linewidth,height=0.18\textheight,keepaspectratio]{#1} \\[2pt]
\scriptsize
\begin{tabular}{@{}lll@{}}
\toprule
Target (Walls) & Fine & Coarse \\
\midrule
Predicted    & #3 & #5 \\
Ground truth & #4 & #6 \\
\bottomrule
\end{tabular}
\end{minipage}}
\end{subfigure}}

\predpanel
  {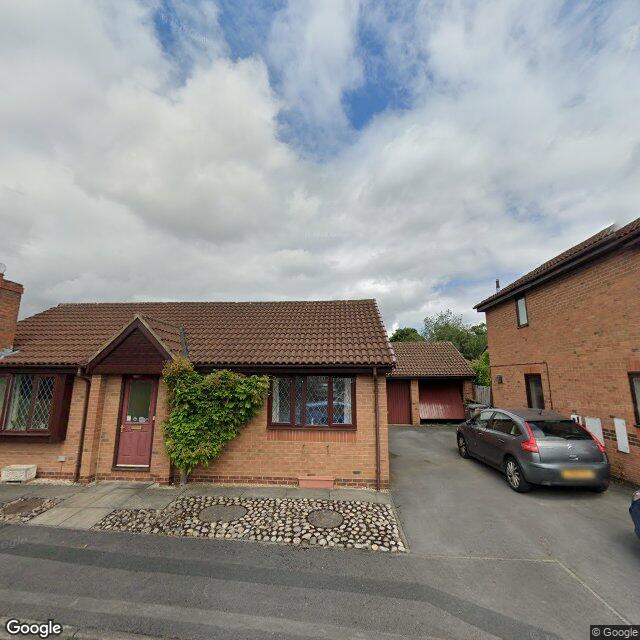}
  {(a) Correct prediction}
  {Good} {Good}
  {Good} {Good}
\hfill
\predpanel
  {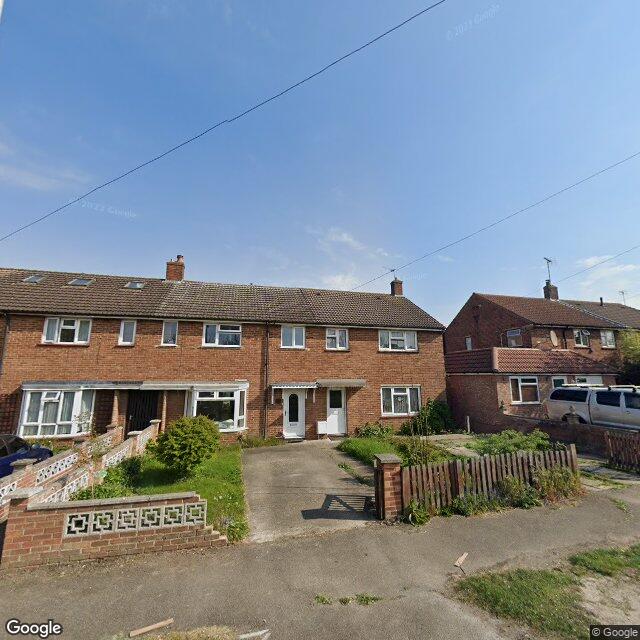}
  {(b) Correct prediction}
  {Average} {Average}
  {Average} {Average}

\vspace{0.8em}

\predpanel
  {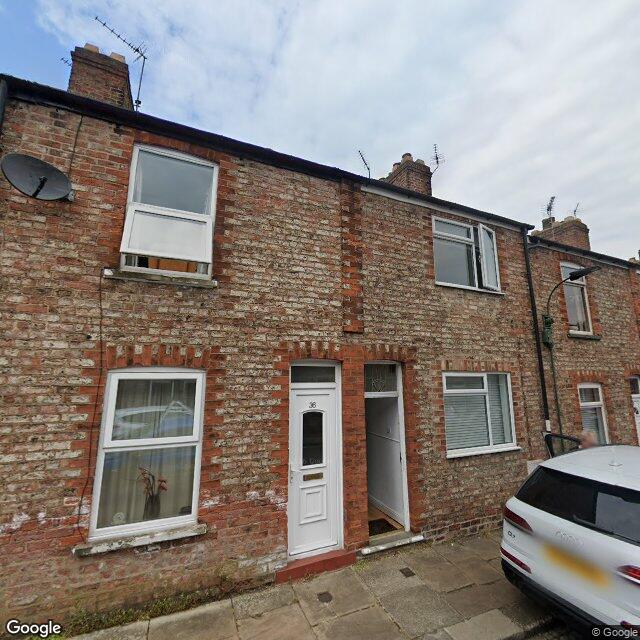}
  {(c) Adjacent-band error}
  {Very Poor} {Poor}
  {Poor} {Poor}
\hfill
\predpanel
  {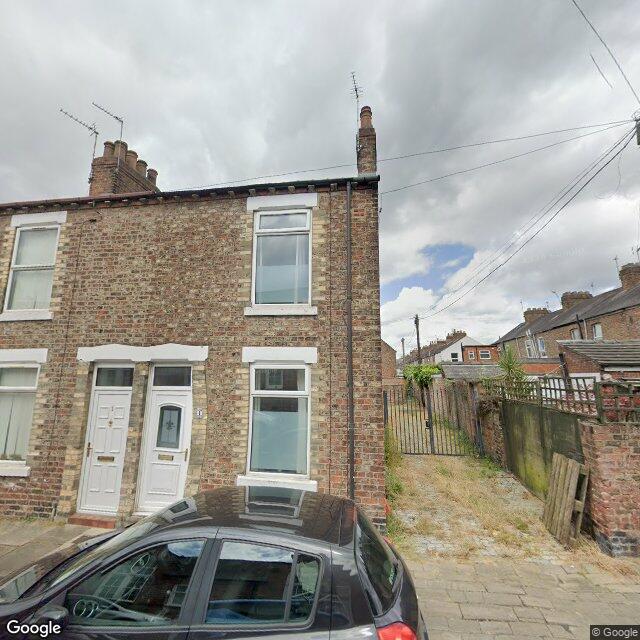}
  {(d) Failure case}
  {Very Poor} {Very Good}
  {Poor} {Good}

\caption{Qualitative examples from the HOVE (ViT-B/16 backbone from a single training run) wall-efficiency model on the held-out test set. Each panel shows the input facade image and the predicted versus ground-truth labels at both fine and coarse resolutions. (a)--(b) show correctly classified examples spanning different wall conditions. (c) shows an adjacent fine-band error that remains correct at the coarse level, illustrating the robustness of coarse-label prediction for triage. (d) shows a failure case where both fine and coarse predictions are incorrect. Images: \textcopyright\ Google Street View, used under research terms.}
\label{fig:prediction-examples}
\end{figure}

Figure~\ref{fig:prediction-examples} illustrates the qualitative behaviour of HOVE on representative test-set cases for wall energy efficiency, the strongest of the four prediction targets. Panels (a) and (b) show correctly classified examples at both fine and coarse resolutions, where the facade evidence aligns clearly with the ground-truth label. Panel (c) illustrates a typical adjacent-band error: the model predicts Very Poor when the ground truth is Poor at the fine resolution, but both labels collapse to the same coarse class. Panel (d) shows a more severe failure case, where the predicted and ground-truth labels disagree at both resolutions. Such cases typically involve dwellings whose exterior appearance gives a misleading impression of the underlying wall condition, often because insulation or other treatments are not visible from the street. These examples make the observability bottleneck clearer, and HOVE improves the use of visible energy-related features, but cannot resolve cases where the relevant evidence cannot be seen from street view images.

\begin{figure}[H]
\centering
\begin{subfigure}[t]{0.48\textwidth}
    \centering
    \includegraphics[width=\linewidth]{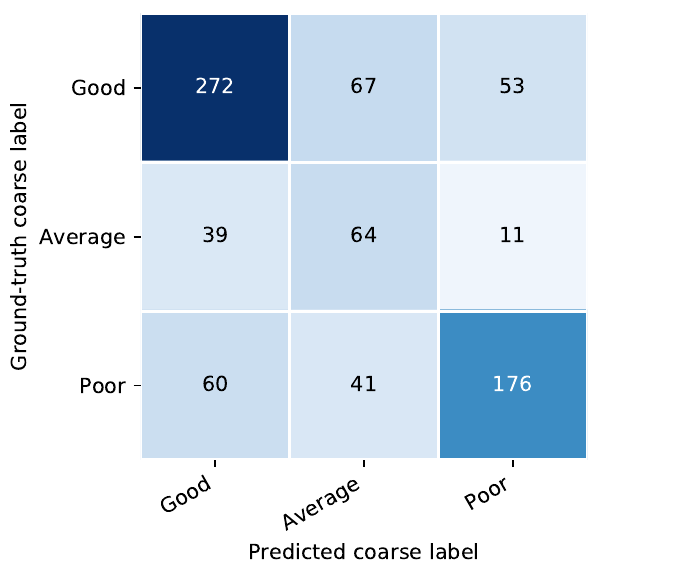}
    \caption{Walls}
    \label{fig:cm-wall}
\end{subfigure}\hfill
\begin{subfigure}[t]{0.48\textwidth}
    \centering
    \includegraphics[width=\linewidth]{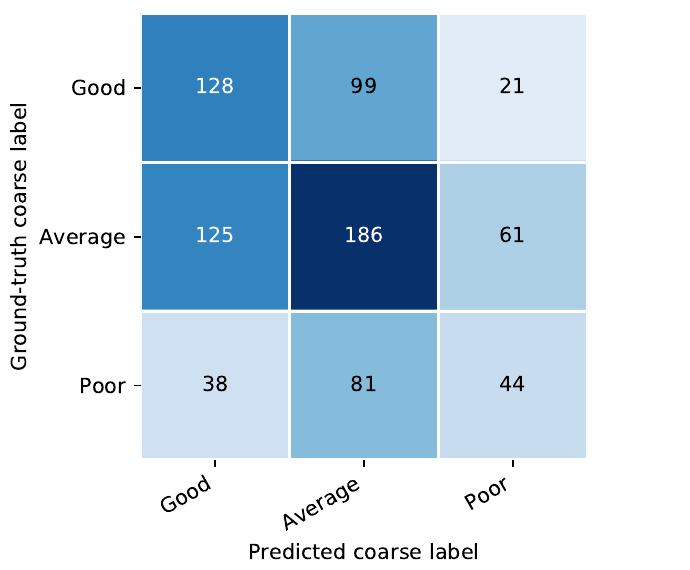}
    \caption{Windows}
    \label{fig:cm-window}
\end{subfigure}

\vspace{0.8em}

\begin{subfigure}[t]{0.48\textwidth}
    \centering
    \includegraphics[width=\linewidth]{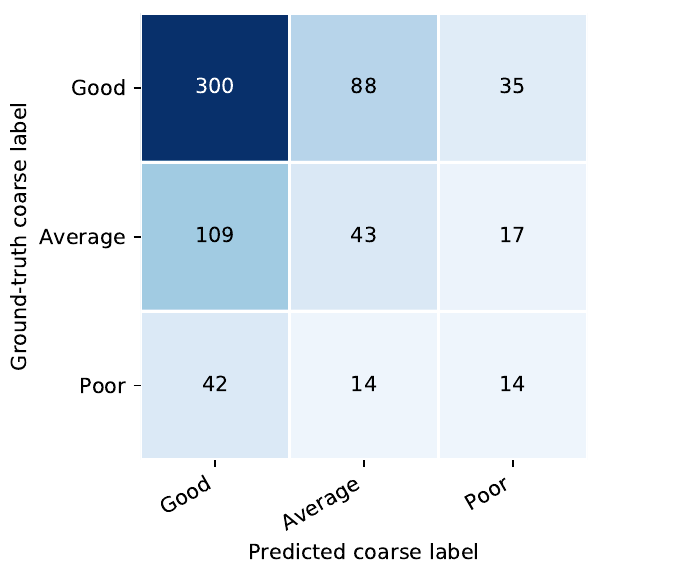}
    \caption{Roof}
    \label{fig:cm-roof}
\end{subfigure}\hfill
\begin{subfigure}[t]{0.48\textwidth}
    \centering
    \includegraphics[width=\linewidth]{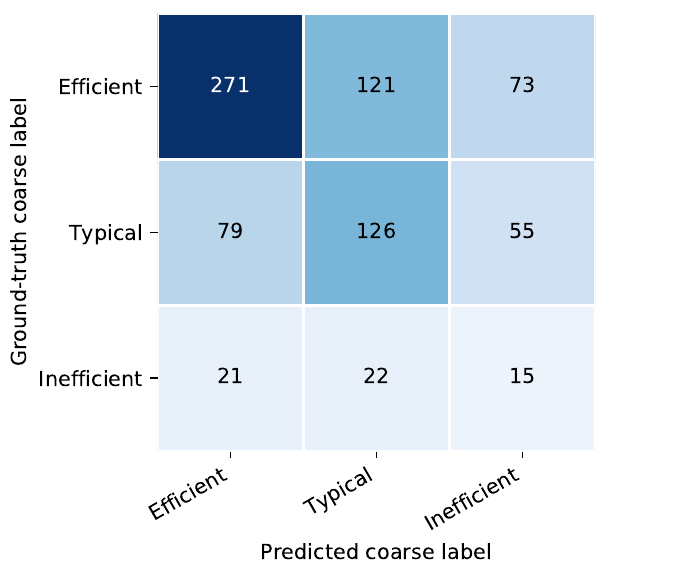}
    \caption{Overall EPC band}
    \label{fig:cm-overall}
\end{subfigure}

\caption{Confusion matrices for HOVE with ViT-B/16 on the held-out test set at coarse-label resolution from one single training run, across the four prediction targets. Rows correspond to ground-truth labels and columns to predicted labels. Component-level targets (walls, windows, roof) use three classes (Good, Average, Poor); the overall EPC band uses three classes (Efficient, Typical, Inefficient).}
\label{fig:confusion-matrices}
\end{figure}

Figure~\ref{fig:confusion-matrices} reports confusion matrices for HOVE with ViT-B/16 on the held-out test set at coarse-label resolution, across the four prediction targets. The matrices reveal patterns that the aggregate macro-F1 numbers do not show. For instance, for walls, the diagonal is strong and well-distributed across all three classes: 272 of 392 Good cases, 64 of 114 Average cases, and 176 of 277 Poor cases are correctly predicted, with the Average class as the most frequently confused middle class. Direct Good-Poor confusion occurs in 113 of 783 cases ($\sim$14\%). For windows, the model defaults toward the Average class, which is the most populous in the test set: 186 of 372 Average cases are correctly identified, while the Good and Poor classes are heavily confused with Average (99 of 248 Good cases and 81 of 163 Poor cases are predicted as Average). This indicates a moderate central-class bias on the window target.

For roofs, the matrix exposes a more severe imbalance: the test set is dominated by Good cases (423 of 662), and the model strongly over-predicts this class, correctly classifying 300 of 423 Good cases but only 43 of 169 Average and 14 of 70 Poor cases. Many Average and Poor cases are predicted as Good (109 and 42 cases respectively), while many street-view captures do not expose the roof clearly enough. 
For the overall EPC band, most errors are between adjacent classes. Of the 371 errors, 200 lie on the Efficient to Typical boundary and 77 on the Typical to Inefficient boundary. The direct Efficient to Inefficient confusion, which would be the most damaging in this setting, occurs in 94 cases, 12\% of the test set. Three quarters of the errors (277 of 371) are therefore between adjacent bands.

In summary, the direct VLM baselines show that prompting a base VLM is not sufficient for reliable building energy assessment in this setting. 
LoRA adaptation substantially improves the performance, but still underperforms both the visual-only and HOVE models. This suggests that the VLM is more useful as a source of structured local facade attributes. 
Combining those attributes with supervised visual features improves over the visual-only model on all three backbones at both label resolutions, by 0.9 to 1.9 points at coarse and 0.9 to 1.8 points at fine resolution, with every one of the six differences significant over 10 seeds. The margins are modest but consistent, and they are not uniform across targets. %

Previous work classifies buildings as efficient (A to D) or inefficient (E to G) \citep{mayer2023estimating}. The same binary split was evaluated on the test set, in which the inefficient class is 7.4\% of buildings. Models trained on the binary label reach 53.5\% macro-F1 for HOVE and 51.4\% for the visual-only model, averaged over 10 seeds and three backbones. Summing the E, F, and G probabilities of the seven-band models gives 53.9\% and 52.5\%. HOVE is ahead in all 10 seeds in both cases, and a predictor of the majority class scores 48.1\%. The previous study reports 60.7\% macro-F1 from street view alone and 64.6\% with aerial imagery, land surface temperature, and footprints added. The two figures are not directly comparable because the datasets differ. In particular, the inefficient class is 34\% of buildings in that study against 7.4\% here, and the F1 of a class falls as it becomes rarer.

\subsubsection{Time gap and recorded retrofit measures} 
Table~\ref{tab:timegap} stratifies the test set by the timing of image capture relative to the EPC inspection and by whether the certificate records a retrofit measure. Performance is not uniform over the timing of the image. HOVE's accuracy rises from 51.9\% for images taken more than a year before the inspection, through 53.8\% and 54.3\% for images within a year on either side, to 57.3\% for images taken more than a year after it, and macro-F1 follows the same order (42.7\%, 45.9\%, 46.1\%, 47.3\%). %
An image taken well before an assessment cannot show work carried out up to it, whereas an image taken afterwards can, which is one explanation.

\begin{table}[H]
\centering
\caption{Coarse-label test performance of HOVE and the visual-only baseline by the timing of image capture relative to the EPC inspection, and by whether the certificate records a retrofit measure. Accuracy (\%) is the share of correct predictions in the group, averaged over the four prediction targets, 10 seeds, and three backbones. $n$ is the number of test buildings in the group.}
\label{tab:timegap}
\resizebox{\textwidth}{!}{%
\begin{tabular}{lrrrrr}
\toprule
\multirow{2}{*}{Group} & \multirow{2}{*}{$n$} & \multicolumn{2}{c}{HOVE} & \multicolumn{2}{c}{Visual-only} \\
\cmidrule{3-4}\cmidrule{5-6}
 & & Accuracy & Macro-F1 & Accuracy & Macro-F1 \\
\midrule
\multicolumn{6}{l}{\textit{Image relative to EPC}} \\
More than 1 year before & 283 & 51.9 & 42.7 & 50.7 & 41.9 \\
Up to 1 year before & 200 & 53.8 & 45.9 & 52.0 & 44.2 \\
Up to 1 year after & 156 & 54.3 & 46.1 & 52.2 & 44.4 \\
More than 1 year after & 144 & 57.3 & 47.3 & 55.3 & 45.4 \\
\midrule
\multicolumn{6}{l}{\textit{Retrofit recorded on EPC}} \\
No retrofit recorded & 547 & 54.5 & 44.5 & 52.5 & 42.7 \\
Retrofit recorded & 236 & 52.1 & 35.8 & 51.2 & 36.2 \\
\bottomrule
\end{tabular}%
}
\end{table}

An EPC does not record modernisation. It describes the fabric as the assessor found it, and the only retrofit it reveals is one whose RdSAP description cannot apply to the building as built, a filled cavity, internal or external wall insulation, or solar equipment. 
The pattern is the observability bottleneck in its clearest form. A filled cavity or internal insulation is invisible from the street, so a facade model cannot separate an insulated wall from an uninsulated one of the same type. 

\subsubsection{Commercial models on a test subset} 
For reference, five commercial VLMs were run zero-shot on a fixed subset of 100 test buildings (21 Cambridge, 26 Oxford, 53 York, stratified by the walls label), with four direct-classification calls per building from the same prompt family as the local zero-shot baseline and one attribute-extraction call with the schema of \ref{app:extraction}. Table~\ref{tab:commercial} compares them with the local models on the same 100 buildings, the trained models being averaged over 10 seeds and three backbones. %
It can be seen that the best commercial model, Gemini 3.8 Flash, matches trained HOVE on average without any training (45.9 against 46.0 coarse, 30.8 against 31.2 fine). The other four commercial models fall below the trained visual-only baseline at coarse resolution and well below it at fine resolution, and all five are far ahead of the local 7B model used zero-shot. 
 
\begin{table}[H]
\centering
\caption{Commercial VLMs on a fixed subset of 100 test buildings, compared with the local models on the same buildings. Macro-F1 (\%) averaged over the four prediction targets. Commercial models are zero-shot direct classifiers. Trained models are averaged over 10 seeds and three backbones. Cost is the measured API cost per 1,000 buildings for the four classification calls and one extraction call per building, at the prices in force when the runs were made.}
\label{tab:commercial}
\resizebox{\textwidth}{!}{%
\begin{tabular}{lrrr}
\toprule
Model & Coarse & Fine & Cost per 1,000 buildings \\
\midrule
\multicolumn{4}{l}{\textit{Commercial, zero-shot}} \\
Gemini 3.8 Flash & 45.9 & 30.8 & \$9.0 \\
GPT-5.6 Terra & 40.7 & 21.8 & \$14.4 \\
GPT-5.6 Sol & 40.0 & 20.8 & \$13.0 \\
Claude Sonnet 5 & 37.5 & 16.4 & \$12.5 \\
GPT-5.6 Luna & 35.8 & 15.9 & \$1.6 \\
\midrule
\multicolumn{4}{l}{\textit{Local, same 100 buildings}} \\
Qwen2.5-VL-7B zero-shot & 19.9 & 13.3 & GPU only \\
Qwen2.5-VL-7B LoRA & 39.3 & 28.1 & GPU only \\
Visual-only baseline, trained & 42.9 & 27.6 & GPU only \\
HOVE, trained & 46.0 & 31.2 & GPU only \\
\bottomrule
\end{tabular}
}
\end{table}

\subsubsection{Operational Evaluation Under an Inspection Budget}
\label{sec:exp-budget}

Pre-screening is a ranking task. An authority with a budget to inspect a share of its stock wants the buildings most likely to be inefficient at the top of the list, and the question is how many of the inefficient buildings it finds for a given budget. Macro-F1 does not answer it. For each target, test buildings are ranked by the model's probability of the worst coarse class (Poor for walls, windows, and roof and Inefficient for the overall rating). 
For an inspection budget $k$, this paper computes the share of truly worst-class buildings in the top $k$ (recall at $k$). Random selection gives recall equal to the budget. Table~\ref{tab:budget} gives recall at budgets of 20\%, 30\%, and 50\%, averaged over the 10 seeds and three backbones, and the lift at 20\%, which is recall divided by the budget.
Inspecting the 20\% of buildings that HOVE ranks highest finds 1.7 to 2.3 times as many worst-class buildings as inspecting 20\% at random. 

Recall rises with the budget on every target. For walls, HOVE finds 46\% of Poor walls when 20\% of the stock is inspected, 62\% at 30\%, and 81\% at 50\%. For the overall rating, it finds 35\% of Inefficient buildings at 20\%, 47\% at 30\%, and 69\% at 50\%, against 20\%, 30\%, and 50\% for random selection. Windows is the weakest target at every budget and roof lies between windows and walls. HOVE prioritises inspection and does not replace it.

\begin{table}[H]
\centering
\caption{Operational performance of HOVE as a ranker, averaged over 10 seeds and three backbones. Buildings are ranked by the predicted probability of the worst coarse class. Recall at a budget is the share of worst-class buildings found when that share of the stock is inspected in ranked order.}
\label{tab:budget}
\begin{tabular}{lrrrr}
\toprule
Worst class & Recall & Recall & Recall & Lift \\
 & at 20\% & at 30\% & at 50\% & at 20\% \\
\midrule
Walls, Poor & 46\% & 62\% & 81\% & 2.3$\times$ \\
Windows, Poor & 31\% & 41\% & 60\% & 1.6$\times$ \\
Roof, Poor & 38\% & 50\% & 68\% & 1.9$\times$ \\
Overall rating, Inefficient & 35\% & 47\% & 69\% & 1.7$\times$ \\
\bottomrule
\end{tabular}
\end{table}

In summary, HOVE improves on the visual-only baseline by 0.9 to 1.9 coarse and 0.9 to 1.8 fine macro-F1 points, depending on the backbone, and it returns the extracted attributes with each flagged building, which a visual-only ranking does not provide. Such information is useful in planning inspection visits in practice. The zero-shot and LoRA-tuned VLM baselines can be prompted for the same attributes, but their average coarse macro-F1 of 20.2\% and 39.5\% is well below the 44.5\% to 46.1\% of HOVE.

\subsection{Ablation Study}
\label{sec:exp-ablation}
 
To identify the contribution of each component, HOVE is assembled from a visual-only model in five steps, each of which switches on exactly one of its components with every other setting held fixed. Table~\ref{tab:variants} defines the variants. S0 is HOVE trained with the attribute inputs replaced by zeros and the consistency loss off. The steps add multimodal fusion, the consistency loss, visual fine-tuning, the learned gate, and the gate regulariser in turn, the last step giving HOVE. Because a single sequence measures each component at only one setting of the others, S2 is also continued by switching on gating before fine-tuning (S3$'$, which is HOVE with the encoder frozen). The effect of each step is reported in Table~\ref{tab:ablation-results}.
 
\begin{table}[H]
\centering
\caption{Ablation variants, defined by which of the five components of HOVE are switched on. S1 to S5 start from the visual-only model S0 and switch on one component per row, in the order of the columns, so that S5 is HOVE. S3 and S3$'$ are the two possible next steps from S2, fine-tuning or gating, and both lead to HOVE. Every setup is trained with ten seeds per backbone and target.}
\label{tab:variants}
\resizebox{\textwidth}{!}{%
\begin{tabular}{lccccc}
\toprule
Variant & Multimodal fusion & Hierarchical consistency & Visual fine-tuning & Learned gating & Expert-prior regularisation \\
\midrule
S0: visual only & $\times$ & $\times$ & $\times$ & $\times$ & $\times$ \\
S1: adds multimodal fusion & \checkmark & $\times$ & $\times$ & $\times$ & $\times$ \\
S2: adds hierarchical consistency & \checkmark & \checkmark & $\times$ & $\times$ & $\times$ \\
S3: adds visual fine-tuning & \checkmark & \checkmark & \checkmark & $\times$ & $\times$ \\
S3$'$: adds learned gating and regulariser instead, encoder frozen & \checkmark & \checkmark & $\times$ & \checkmark & \checkmark \\
S4: adds learned gating & \checkmark & \checkmark & \checkmark & \checkmark & $\times$ \\
S5: adds expert-prior regularisation (HOVE) & \checkmark & \checkmark & \checkmark & \checkmark & \checkmark \\
\bottomrule
\end{tabular}%
}
\end{table}
 
\begin{table}[H]
\centering
\caption{Test macro-F1 (\%) of the ablation variants of Table~\ref{tab:variants}, averaged over the four prediction targets and over 10 seeds, for each backbone and for the backbone mean. The highest mean in each column within each label block is in bold. The two difference rows give the total gain of HOVE over the visual-only model S0 and over S1 (the combined contribution of the four components added after fusion).}
\label{tab:ablation-results}
\resizebox{\textwidth}{!}{%
\begin{tabular}{lrrrr}
\toprule
Variant & ResNet-50 & ViT-B/16 & EfficientNet-B0 & Mean \\
\midrule
\multicolumn{5}{l}{\textit{Coarse labels}} \\
S0: visual only & 44.2 & 42.6 & 42.6 & 43.2 \\
S1: adds multimodal fusion & 45.5 & 44.2 & 44.0 & 44.5 \\
S2: adds hierarchical consistency & 45.5 & 43.8 & 43.9 & 44.4 \\
S3: adds visual fine-tuning & 45.5 & 44.8 & 44.8 & 45.0 \\
S3$'$: adds learned gating and regulariser instead, encoder frozen & 45.7 & 44.5 & 44.2 & 44.8 \\
S4: adds learned gating & 46.0 & \textbf{45.0} & \textbf{44.9} & \textbf{45.3} \\
S5: adds expert-prior regularisation (HOVE) & \textbf{46.1} & \textbf{45.0} & 44.5 & 45.2 \\
HOVE minus S0 & 1.9 & 2.4 & 1.9 & 2.0 \\
HOVE minus S1 & 0.6 & 0.8 & 0.5 & 0.7 \\
\midrule
\multicolumn{5}{l}{\textit{Fine labels}} \\
S0: visual only & 28.1 & 27.8 & 27.3 & 27.7 \\
S1: adds multimodal fusion & 30.0 & 29.0 & 28.6 & 29.2 \\
S2: adds hierarchical consistency & 30.1 & 28.9 & 28.7 & 29.3 \\
S3: adds visual fine-tuning & 30.0 & 29.5 & 28.6 & 29.4 \\
S3$'$: adds learned gating and regulariser instead, encoder frozen & \textbf{30.3} & 29.3 & 28.5 & 29.4 \\
S4: adds learned gating & 30.1 & \textbf{29.7} & \textbf{28.8} & \textbf{29.5} \\
S5: adds expert-prior regularisation (HOVE) & 30.0 & 29.5 & \textbf{28.8} & 29.4 \\
HOVE minus S0 & 1.9 & 1.7 & 1.5 & 1.7 \\
HOVE minus S1 & 0.0 & 0.5 & 0.2 & 0.2 \\
\bottomrule
\end{tabular}%
}
\end{table}
 
Multimodal fusion is the main source of HOVE's improvement. Fusing VLM-extracted attributes with gates fixed to the expert priors raises coarse macro-F1 by 1.3 points and fine macro-F1 by 1.5 points for the backbone mean, and by at least 1.2 points on every backbone at both resolutions, which is about two thirds of the coarse gain of HOVE over S0 (2.0 points) and nearly all of the fine gain (1.7 points). 
The visual representation and the semantic attributes are derived from the same facade image, by the visual encoder and the attribute encoder respectively. The gain therefore comes from the VLM's semantic interpretation of the facade image rather than from an additional data source.
The gain is concentrated on walls, and Table~\ref{tab:knockout} shows the contribution of wall type and construction age to it.
Visual fine-tuning and the learned gate each add a small coarse-level gain. Fine-tuning adds 0.6 points with the prior gate (S3 vs S2), on ViT-B/16 and EfficientNet-B0 but not on ResNet-50, and the learned gate adds 0.3 under fine-tuning (S4 vs S3). The alternative step S3$'$ gives the same picture in the other order. Gating with its regulariser adds 0.4 points at the frozen encoder (S3$'$ vs S2), fine-tuning then adds 0.4 with gating on (HOVE vs S3$'$), and the gating $\times$ fine-tuning interaction is $-0.2$.
 
The consistency loss and the gate regulariser have limited impact on macro-F1, the differences being within 0.4 points on every backbone and within 0.1 points for the backbone mean. Their role is structural. The consistency loss makes the coarse head track the aggregated fine head so that the two outputs of one model agree, and the regulariser keeps the learned gates close to the expert priors so that they remain interpretable as observability. 
The four components added after fusion contribute 0.7 points at coarse and 0.2 points at fine resolution, of which the learned gate contributes 0.3 coarse points. Most improvement comes from multimodal fusion.

\subsubsection{Coarse head versus decoding from the fine head} 

Table~\ref{tab:head-decoders} compares the coarse head with the coarse prediction obtained by aggregating the fine-head probabilities (Section~\ref{sec:method-heads}), and reports how often the two agree. The coarse head is more accurate on every variant, by 1.5 points for S1, 0.9 for S2, and 1.1 for HOVE, in all 10 seeds in each case. A plausible reason is that the fine head is trained with inverse-frequency weights over the fine classes, which shifts probability mass towards rare fine classes, so that the summed distribution is not calibrated for the coarse decision. In comparison, the coarse head is trained on the coarse labels with weights computed over the coarse classes. The consistency loss (S2 against S1) raises agreement between the two decoders by 2.8 points.
 
\begin{table}[H]
\centering
\caption{Agreement between the two decoders and coarse-label macro-F1 (\%) obtained from the same checkpoint. Coarse head is the output of the separate coarse head, and aggregation sums the fine-head probabilities within each coarse class and takes the argmax ($\arg\max \mathbf{M} p_{\text{fine}}$). Agreement is the share of test buildings on which the two decoders give the same coarse class.}
\label{tab:head-decoders}
\resizebox{\textwidth}{!}{%
\begin{tabular}{lrrr}
\toprule
\multirow{2}{*}{Model} & \multirow{2}{*}{Agreement (\%)} & \multicolumn{2}{c}{Coarse macro-F1 (\%)} \\
\cmidrule{3-4}
 & & Coarse head & Aggregation \\
\midrule
S1 dual heads, $\lambda_1 = 0$, frozen encoder & 85.8 $\pm$ 2.5 & 44.5 $\pm$ 0.4 & 43.0 $\pm$ 0.8 \\
S2 dual heads, $\lambda_1 = 0.3$, frozen encoder & 88.7 $\pm$ 1.7 & 44.4 $\pm$ 0.2 & 43.5 $\pm$ 0.6 \\
HOVE & 89.5 $\pm$ 1.9 & 45.2 $\pm$ 0.5 & 44.1 $\pm$ 0.6 \\
HOVE, checkpoint selected on fine F1 & 91.9 $\pm$ 1.1 & 44.5 $\pm$ 0.6 & 43.7 $\pm$ 0.7 \\
\bottomrule
\end{tabular}
}
\end{table}

\subsubsection{Sensitivity to the observability priors} 
The priors of Table~\ref{tab:observability} enter HOVE as an input to the gate network and as the target of the gate regulariser. To test how much the results depend on their values, HOVE was retrained with the regulariser pulling the gate towards a perturbed table (each weight shifted by up to $\pm 0.15$, one draw per seed), with the same 10 seeds, backbones, and targets as the ablation.
 
\begin{table}[H]
\centering
\caption{Sensitivity of HOVE to the observability priors. Test macro-F1 (\%), averaged over the four prediction targets and over 10 seeds, for each backbone and for the backbone mean. The first row is HOVE as reported in Table~\ref{tab:ablation-results}. The second retrains HOVE with the gate regulariser pulling the learned gate towards a perturbed table in which each weight is shifted by a random amount of up to $\pm 0.15$.}
\label{tab:prior-sensitivity}
\resizebox{\textwidth}{!}{%
\begin{tabular}{lrrrr}
\toprule
Prior table & ResNet-50 & ViT-B/16 & EfficientNet-B0 & Mean \\
\midrule
\multicolumn{5}{l}{\textit{Coarse labels}} \\
Expert priors & 46.1 & 45.0 & 44.5 & 45.2 \\
Perturbed priors & 46.0 & 45.0 & 44.8 & 45.2 \\
\multicolumn{5}{l}{\textit{Fine labels}} \\
Expert priors & 30.0 & 29.5 & 28.8 & 29.4 \\
Perturbed priors & 30.2 & 29.7 & 28.4 & 29.4 \\
\bottomrule
\end{tabular}
}
\end{table}
 
As shown in Table~\ref{tab:prior-sensitivity}, priors have quite limited impact on performance. Perturbed priors do not change the backbone mean at either resolution and do not change any individual backbone by more than 0.4 points. What the priors determine is the gate values. The results are therefore insensitive to the exact values chosen, which is a practical advantage, since the weights can be read and edited by an expert without retraining at high risk.

\subsubsection{Spatial Generalisation for per-city and cross-city evaluation}
\label{sec:exp-loco}
 
The main split is random at the building level and not grouped spatially. This section therefore reports two further evaluations. In the per-city evaluation, the models are scored separately on the test buildings of each city. In the leave-one-city-out evaluation, the model is trained on the other two cities only and tested on every building of the held-out city. The two training cities are divided 85/15 into training and validation, and all hyperparameters are unchanged. No street, postcode, neighbourhood, or city-level context of any test building is seen during training. Table~\ref{tab:loco} compares HOVE with the visual-only baseline in both settings, averaged over the four targets and the three backbones, with paired differences over seeds. Per-target cross-city results are given in \ref{app:loco}.
 
\begin{table}[H]
\centering
\caption{Per-city (in-distribution) and cross-city (leave-one-city-out) test macro-F1 (\%), averaged over the four prediction targets and the three visual backbones. (mean $\pm$ standard deviation over seeds, 10 seeds in-distribution, 3 seeds cross-city). $n$ gives the number of test buildings in each setting. $\Delta$ is paired difference HOVE $-$ visual-only over seeds, with 95\% confidence interval. $^{*}$ denotes $p<0.05$ (paired $t$-test).}
\label{tab:loco}
\resizebox{\textwidth}{!}{%
\begin{tabular}{llcrrrrrr}
\toprule
\multirow{2}{*}{Labels} & \multirow{2}{*}{Test city} & \multirow{2}{*}{$n$ (in-dist / cross)} & \multicolumn{3}{c}{In-distribution} & \multicolumn{3}{c}{Cross-city transfer} \\
\cmidrule{4-6}\cmidrule{7-9}
 & & & Visual-only & HOVE & $\Delta$ [95\% CI] & Visual-only & HOVE & $\Delta$ [95\% CI] \\
\midrule
Coarse & Cambridge & 161 / 803 & 41.9 $\pm$ 0.6 & 43.9 $\pm$ 1.2 & +2.0 [+1.1, +3.0]$^{*}$ & 43.2 $\pm$ 0.4 & 45.4 $\pm$ 0.6 & +2.2 [$-$0.2, +4.7] \\
Coarse & Oxford & 202 / 1,014 & 40.4 $\pm$ 0.9 & 42.4 $\pm$ 0.8 & +2.0 [+1.4, +2.6]$^{*}$ & 42.2 $\pm$ 0.2 & 43.2 $\pm$ 1.2 & +1.0 [$-$2.2, +4.1] \\
Coarse & York & 420 / 2,095 & 44.8 $\pm$ 0.8 & 45.8 $\pm$ 0.5 & +0.9 [+0.2, +1.7]$^{*}$ & 41.6 $\pm$ 0.4 & 42.4 $\pm$ 0.1 & +0.9 [+0.1, +1.6]$^{*}$ \\
\midrule
Fine & Cambridge & 161 / 803 & 26.1 $\pm$ 0.5 & 27.7 $\pm$ 0.8 & +1.5 [+1.0, +2.1]$^{*}$ & 27.4 $\pm$ 0.5 & 28.8 $\pm$ 0.4 & +1.4 [+1.1, +1.6]$^{*}$ \\
Fine & Oxford & 202 / 1,014 & 26.6 $\pm$ 0.6 & 27.0 $\pm$ 1.0 & +0.4 [$-$0.4, +1.3] & 27.0 $\pm$ 0.5 & 27.8 $\pm$ 0.3 & +0.8 [$-$0.3, +1.8] \\
Fine & York & 420 / 2,095 & 28.8 $\pm$ 0.7 & 30.4 $\pm$ 0.6 & +1.6 [+0.8, +2.5]$^{*}$ & 24.9 $\pm$ 0.4 & 26.4 $\pm$ 0.1 & +1.6 [+0.9, +2.2]$^{*}$ \\
\bottomrule
\end{tabular}%
}
\end{table}
 
Two results can be found here. First, the advantage of HOVE over the visual-only baseline is still there with the removal of the test city from training. HOVE is ahead in all six cross-city cells, by $+0.9$ to $+2.2$ points at coarse and $+0.8$ to $+1.6$ points at fine resolution. And these margins match the in-distribution margins on the same cities ($+0.9$ to $+2.0$ and $+0.4$ to $+1.6$). The gain from observability-gated VLM attributes is therefore not caused by spatially correlated training and test buildings. 
Second, absolute performance on an unseen city stays within the in-distribution range (coarse 42.4 to 45.4\% against 42.4 to 45.8\%, fine 26.4 to 28.8\% against 27.0 to 30.4\%). For Cambridge and Oxford, cross-city performance is marginally higher than the in-distribution per-city score, indicating no transfer penalty. But for York it is 3.4 (coarse) and 4.0 (fine) points lower. One reason is that York holds 54\% of the dataset, so its fold trains on roughly 40\% fewer buildings than the main split. Another reason could be that York is the only city of the three outside the south of England.

\subsubsection{Reliability of the extracted attributes.}
Before the extracted attributes are used as inputs, they are compared with the EPC record of the same building. Table~\ref{tab:attribute-validation} reports, for each attribute, the share of null responses, the number of scored buildings, accuracy against the record, and the accuracy of always predicting the record's most frequent class. The EPC is a stronger reference than an annotation of the pictures for the attributes, because the assessor saw the building, but it is not a facade annotation. A disagreement can be an error of the VLM or a property that the facade does not show, and the two cannot be separated here.
 
Two attributes carry information beyond the majority class. Construction period is correct for 31\% of buildings against a 14\% majority and property type for 69\% against 62\%. Glazing type, glazed area, solar PV, and solar thermal agree with the record at the majority rate because their classes are nearly constant in this stock (99\% double glazed, 92\% normal glazed area, 2\% solar PV, 1\% solar thermal). 
Some attributes show low agreement with the record. Wall type matches it for only 23\% of buildings. The record gives the wall construction, and 62\% of the buildings have cavity walls. The VLM describes 87\% of facades as solid brick. It reports the visible material, not the construction behind it. Wall insulation is null for 38\% of buildings and agrees at the majority rate for the rest. The attributes should therefore be read as follows when used as inputs. Construction period and property type are estimates of the building's age and type. The four glazing and solar attributes are correct for most buildings but carry little information in this stock, while wall type and wall insulation do not reflect the construction or the insulation state behind the facade.

\begin{table}[H]
\centering
\caption{Agreement between the attributes extracted by Qwen2.5-VL-7B and the EPC record for the 3,912 buildings. $n$ is the number of buildings scored, after mapping EPC values onto the VLM's schema and excluding buildings whose EPC value is missing or outside it.}
\resizebox{\textwidth}{!}{%
\label{tab:attribute-validation}
\begin{tabular}{lrrrr}
\toprule
Attribute & Null (\%) & $n$ & Accuracy (\%) & Majority (\%) \\
\midrule
Property type & 0.1 & 3,909 & 68.6 & 62.1 \\
Wall type & 0.1 & 3,908 & 22.9 & 61.7 \\
Wall insulation & 38.1 & 2,274 & 32.8 & 32.8 \\
Construction age band & 0.1 & 3,668 & 30.5 & 14.3 \\
Glazing type & 0.1 & 2,186 & 96.3 & 99.3 \\
Glazed area & 0.1 & 2,410 & 90.9 & 91.7 \\
Solar PV & 0.2 & 3,904 & 96.8 & 98.0 \\
Solar thermal & 0.2 & 3,904 & 99.3 & 99.3 \\
\bottomrule
\end{tabular}}
\end{table}

The walls target receives more than half of the fusion gain, so it is used to test which attribute the gain depends on. S1 was retrained on this target with wall type removed from its input, and with the construction age removed, over the same 10 seeds and three backbones as before (Table~\ref{tab:knockout}). Without wall type, macro-F1 changes by 0.2 coarse and 0.7 fine points. Without construction age, it falls by 3.0 coarse and 3.2 fine points, which is nearly the whole of the 3.2 coarse and 3.9 fine points that fusion adds on this target. The walls gain therefore depends on the VLM's estimate of the construction age and not on its reading of the wall type. Construction age is also the attribute that agrees with the EPC record well beyond its majority rate (Table~\ref{tab:attribute-validation}).

\begin{table}[H]
\centering
\caption{Effect of removing one attribute from the input on the walls target. Test macro-F1 (\%) averaged over 10 seeds, for each backbone and for the backbone mean. All attributes of the walls refer are targets in Table~\ref{tab:target_attrs}.}
\label{tab:knockout}
\begin{tabular}{lrrrr}
\toprule
Attributes used & ResNet-50 & ViT-B/16 & EfficientNet-B0 & Mean \\
\midrule
\multicolumn{5}{l}{\textit{Coarse labels}} \\
All attributes & 58.4 & 57.7 & 56.9 & 57.7 \\
Without wall type & 58.5 & 58.2 & 56.9 & 57.9 \\
Without construction age & 55.8 & 54.6 & 53.6 & 54.7 \\
\midrule
\multicolumn{5}{l}{\textit{Fine labels}} \\
All attributes & 42.2 & 41.2 & 40.0 & 41.1 \\
Without wall type & 41.9 & 40.4 & 39.0 & 40.4 \\
Without construction age & 37.3 & 39.5 & 36.8 & 37.9 \\
\bottomrule
\end{tabular}
\end{table}

\subsection{Discussion}
\label{sec:exp-discussion}

HOVE outperforms all baselines, with the largest margins at coarse resolution. Over 10 training seeds, HOVE improves on the same-backbone visual-only baseline by 0.9 to 1.9 points of average coarse macro-F1 and 0.9 to 1.8 points of fine macro-F1, significantly on every backbone, and it exceeds the LoRA-tuned VLM by 5.1 to 6.6 and 3.3 to 4.5 points and the zero-shot VLM by more than 16 points at either resolution. 
The gains are not explained by spatial leakage between training and test buildings, because under leave-one-city-out evaluation HOVE's margin over the visual-only baseline is unchanged and concentrates on the facade-visible targets. 
The ablation attributes most of this margin to the fusion of VLM-extracted attributes, 1.3 of the 2.0 coarse points and 1.5 of the 1.7 fine points. Visual fine-tuning adds 0.6 coarse points and the learned gate 0.3, and neither changes fine macro-F1. The consistency loss and gate regulariser are more for hierarchical agreement and gate interpretability and have limited impact on accuracy.

Absolute performance is bounded by what facade imagery can reveal. 
Even the strongest model achieves only 30.0\% average fine macro-F1 and 46.1\% average coarse macro-F1 over 10 seeds, with per-target fine performance for HOVE with ResNet-50 ranging from 43.0\% on walls down to 22.2\% on the overall energy rating.
The pattern is clear. Visible features predict well, while hidden ones do not. Walls and windows, whose key attributes are facade-visible, achieve substantially higher macro-F1 than roof and overall energy rating, which depend on hidden attributes. HOVE can improve the performance, but it still indicates that part of the performance ceiling is intrinsic to the exterior-only setting rather than a limitation of the approach.

The confusion matrices in Figure~\ref{fig:confusion-matrices} expose a class-level limitation that aggregate macro-F1 cannot capture: HOVE preserves the dominant classes well but underperforms on minority classes. Recall on the Inefficient class for the overall EPC band is very low, and two factors are responsible. First, the EPC distribution is heavily skewed toward Good and Efficient outcomes in the cities this study sampled, so even inverse-frequency class weighting in the loss cannot fully compensate for the limited number of Inefficient training samples. Second, the same observability bottleneck emphasised throughout the paper also applies here: the visual cues that distinguish Inefficient from Typical properties are simply not sufficient for reliable classification from facade imagery alone. A further source of irreducible error is the label side rather than the model side. 
EPC records and street-view images describe the same property at different points in time. In this dataset, the image is within two years either side of the inspection, and Section~\ref{sec:exp-methods} shows that images taken more than a year before the assessment score about five accuracy points below images taken more than a year after it. Where the label reflects fabric that the facade does not show, no image-based model can resolve the mismatch.
Together with the observability bottleneck, this places a ceiling on the maximum achievable performance that is independent of the model architecture.

Several findings hold despite the limitations of the data. First, a facade image carries useful information to direct inspection, which is needed for the large share of the stock without a current certificate. With the present data, at a 20\% budget, HOVE finds 1.6 to 2.3 times as many worst-class buildings as random selection . In practical use the image is taken within months before the inspection, and Table~\ref{tab:timegap} shows that such images score higher than those taken more than a year before, so a deployment would reproduce this result. 
Second, a facade image can screen some targets but not every target. Walls and windows are predicted far better than roof and the overall rating, and this pattern is the same in every city and backbone. Third, fusing VLM-extracted attributes improves EPC-related predictions even though both inputs come from the same facade image.

The open-weight VLM is more useful as a structured attribute extractor, not as a direct classifier. The zero-shot VLM achieves only 20.2\% average coarse macro-F1 and 12.8\% fine, confirming that prompting a foundation VLM is not sufficient for reliable building energy assessment in this domain. LoRA adaptation substantially improves the VLM (to 39.5\% coarse and 25.5\% fine), but the adapted VLM still underperforms both the visual-only and HOVE models on every backbone/resolution comparison. This pattern indicates that the VLM's value in this task is as a structured attribute extractor rather than as a direct predictor. The supervised fusion of VLM-extracted semantic attributes with visual features captures a broader feature than either modality can represent alone.

The attribute branch has a computational cost that the visual-only model does not, and it should be stated in the units a deployment would use. Attribute extraction with Qwen2.5-VL-7B takes 2.4 to 2.9 seconds per image on one A100 GPU, against tens of milliseconds for a forward pass of the visual backbone, so the VLM accounts for almost all of the inference time. For the 20 million dwellings mentioned in Section~\ref{sec:conclusion}, this is about 14,700 GPU-hours. Three things bound this cost. The extraction is run once per image and cached, it serves all four prediction targets and every later training process. It is repeated only when the imagery is refreshed. 

It should be noted that the observed performance of zero-shot Qwen2.5-VL on direct target prediction should be interpreted in the context of model size: a seven-billion-parameter open-weight VLM, while capable in many vision-language tasks, may underperform commercial frontier VLMs on highly specialised domain inference. HOVE's design responds to this performance constraint by treating the VLM as a source of structured intermediate attributes rather than as a direct predictor, allowing the architecture to extract value from a small, deployable model even where direct prediction is unreliable. HOVE is expected to scale gracefully to larger VLMs with stronger zero-shot extraction. Its value is demonstrated here under the more demanding scenario of a small open-weight backbone, which also enables the single-GPU, privacy-preserving deployment.

The framework was developed on one image source. Street View images are taken from vehicle height at the roadside with a wide field of view, so the visual encoder, which was fine-tuned on them, has learned that viewpoint and would face a domain gap from handheld, close-range pictures \citep{KELLNER2026100912}. It is the component most likely to need re-fine-tuning on a new source. A drone or oblique aerial view makes the roof visible and would raise the priors for solar equipment and roof-related attributes, and a close-range photograph makes brick bond and glazing more legible. Recalibrating them for a new source means editing the table and retraining, with no change to the method.

\section{Conclusion}
\label{sec:conclusion}

This paper has addressed the problem of automating the pre-inspection stage of building energy assessment from street-level facade imagery at scale. 
This paper proposed HOVE, a hierarchical observability-aware vision-language fusion framework that combines visual features from a pretrained image encoder with semantic building attributes extracted by a vision-language model, modulates each attribute by a learned observability gate, applies hierarchical dual-head classification with KL-divergence consistency between fine and coarse outputs, and supports limited fine-tuning of the visual encoder. Evaluated on a multi-city UK dataset of 3{,}912 building images from Cambridge, Oxford, and York, HOVE outperforms both visual-only supervised baselines and direct VLM classifiers across three visual backbones and two label resolutions, with gains over the same-backbone visual-only model of 0.9 to 1.9 macro-F1 points that are significant over 10 training seeds on every backbone, and with its strongest configuration (ResNet-50) achieving 30.0\% fine-label and 46.1\% coarse-label average macro-F1 across four energy-related prediction targets. The advantage over the visual-only baseline is maintained under leave-one-city-out evaluation, in which the test city is entirely unseen during training.

Beyond the specific method, this study contributes a conceptual finding relevant to image-based building inspection more broadly: the observability bottleneck, namely the gap between what is physically visible in a facade image and what is required to determine full energy performance. HOVE engages with this gap by treating the VLM as a structured attribute extractor rather than a direct classifier, and by weighting attributes according to their visual estimability, but it does not eliminate it. The observability bottleneck should be recognised as a fundamental constraint on image-only building characterisation methods, and future progress in this area will depend on framing the inspection task around what facade imagery can reveal rather than treating it as a substitute for full property inspection.

From a practical perspective, HOVE is positioned as a scalable pre-inspection tool that automates the pre-screening stage of the EPC assessment workflow, complementing rather than replacing the in-person procedures mandated by EPC frameworks. Its use at national scale would first require validation on regions, settlement types, and building periods that the dataset does not cover. The UK alone has over 20 million dwellings subject to periodic energy assessment, and a model that can rank buildings by likely inefficiency could help housing authorities, retrofit programmes, and building stock management workflows prioritise inspection effort at this scale. The cross-city results indicate that HOVE transfers to an unseen city within the housing stock studied here, but validation on a more heterogeneous stock is a prerequisite for any such deployment. 
Evaluated as a ranker under an inspection budget, HOVE finds 1.6 to 2.3 times as many inefficient buildings as random selection when the top 20\% of a stock is inspected, which is the basis of its proposed use for prioritising, not replacing, inspection. 
Taking facade images as input, Hove is not a final EPC classifier of individual buildings.
Building HOVE around a small, open-weight VLM further demonstrates that the framework can be deployed end-to-end on a single consumer-grade GPU, supporting reproducibility, privacy-preserving deployment by housing authorities, and large-scale automated screening at an inference cost of a few seconds per building.

Several limitations and directions for future work remain. 
First, the evaluation is restricted to three UK cities. The leave-one-city-out experiment shows that performance and the advantage of HOVE carry over to a city withheld from training, but the three cities share one regulatory regime and broadly similar urban housing typologies. The drop of three to four points observed when the largest and most distinct city (York) is held out shows that transfer is not free. Within the dataset, bungalows and detached houses are under-represented, rural dwellings and other non-urban settlement types are absent, high-rise flats cannot be identified, and terraced buildings and flats are over-represented. Transferring HOVE to other regions, regulatory regimes, climates, and architectural styles would require additional datasets and may benefit from regional fine-tuning. The same applies on the image side. All images come from one source with one acquisition geometry, and camera height, distance, field of view, occlusion by vehicles and vegetation, season, lighting, and the update cycle of the source, whose effect on performance is measured in Section~\ref{sec:exp-methods}, are sources of variation that a deployment on handheld, drone, or other imagery would have to account for, including a recalibration of the observability priors.
Second, fine-label performance is bounded by the observability ceiling, and substantive further improvement on hidden-attribute targets such as insulation and cavity fill status will likely require additional data modalities, including thermal infrared imagery, building age and tenure records, or multi-view street capture, that go beyond single facade images. 
Third, the observability priors were set by one author in consultation with one domain expert. Although the priors have limited impact on performance, a panel-based discussion, or an external measure of attribute visibility such as per-attribute extraction accuracy against manual annotation, would be needed to claim the actual observability.
At last, the modest absolute scores reported here motivate further work on uncertainty quantification: a deployed pre-inspection tool should not simply output a predicted band but should also communicate the confidence of that prediction, so that inspection effort can be allocated under explicit uncertainty. These directions are seen as natural extensions of the framework.

\appendix

\section{Per-target cross-city results}
\label{app:loco}
 
Table~\ref{tab:loco-targets} reports the leave-one-city-out results of Section~\ref{sec:exp-loco} for each prediction target separately. HOVE is at or above the visual-only baseline in 21 of the 24 (city, resolution, target) cells.
 
\begin{table}[H]
\centering
\caption{Cross-city (leave-one-city-out) per-target test macro-F1 (\%) for the visual-only baseline and HOVE, averaged over the three visual backbones (mean $\pm$ standard deviation over 3 seeds). Each row is trained on the other two cities and tested on all buildings of the listed city.}
\label{tab:loco-targets}
\tiny
\begin{tabular}{llrrrrc}
\toprule
\multirow{2}{*}{Test city} & \multirow{2}{*}{Method} & \multicolumn{4}{c}{Per-target macro-F1 (\%)} & Average \\
 & & Walls & Windows & Roof & Overall & F1 (\%) \\
\midrule
\multicolumn{7}{l}{\textit{Coarse labels}} \\
\multirow{2}{*}{Cambridge} & Visual-only & 55.7 $\pm$ 0.6 & 38.4 $\pm$ 1.1 & 36.1 $\pm$ 1.5 & 42.6 $\pm$ 1.6 & 43.2 $\pm$ 0.4 \\
 & HOVE & 58.1 $\pm$ 0.8 & 42.9 $\pm$ 2.6 & 36.9 $\pm$ 0.7 & 43.9 $\pm$ 0.8 & 45.4 $\pm$ 0.6 \\
\cmidrule{2-7}
\multirow{2}{*}{Oxford} & Visual-only & 52.5 $\pm$ 0.8 & 37.3 $\pm$ 0.3 & 38.8 $\pm$ 0.7 & 40.3 $\pm$ 1.3 & 42.2 $\pm$ 0.2 \\
 & HOVE & 52.9 $\pm$ 1.1 & 40.2 $\pm$ 1.5 & 38.5 $\pm$ 2.0 & 41.4 $\pm$ 1.1 & 43.2 $\pm$ 1.2 \\
\cmidrule{2-7}
\multirow{2}{*}{York} & Visual-only & 53.0 $\pm$ 1.8 & 39.3 $\pm$ 0.4 & 34.2 $\pm$ 1.0 & 39.8 $\pm$ 1.7 & 41.6 $\pm$ 0.4 \\
 & HOVE & 54.2 $\pm$ 0.2 & 39.3 $\pm$ 1.1 & 35.8 $\pm$ 0.5 & 40.5 $\pm$ 1.2 & 42.4 $\pm$ 0.1 \\
\midrule
\multicolumn{7}{l}{\textit{Fine labels}} \\
\multirow{2}{*}{Cambridge} & Visual-only & 37.9 $\pm$ 0.8 & 28.5 $\pm$ 0.6 & 22.3 $\pm$ 0.4 & 21.0 $\pm$ 0.8 & 27.4 $\pm$ 0.5 \\
 & HOVE & 39.6 $\pm$ 0.8 & 30.7 $\pm$ 0.7 & 21.8 $\pm$ 0.9 & 23.1 $\pm$ 0.3 & 28.8 $\pm$ 0.4 \\
\cmidrule{2-7}
\multirow{2}{*}{Oxford} & Visual-only & 37.1 $\pm$ 0.7 & 28.4 $\pm$ 1.5 & 21.7 $\pm$ 0.9 & 21.0 $\pm$ 0.4 & 27.0 $\pm$ 0.5 \\
 & HOVE & 38.4 $\pm$ 0.8 & 29.1 $\pm$ 1.0 & 22.4 $\pm$ 1.6 & 21.3 $\pm$ 0.6 & 27.8 $\pm$ 0.3 \\
\cmidrule{2-7}
\multirow{2}{*}{York} & Visual-only & 36.3 $\pm$ 0.5 & 25.3 $\pm$ 0.6 & 20.3 $\pm$ 1.6 & 17.6 $\pm$ 0.7 & 24.9 $\pm$ 0.4 \\
 & HOVE & 37.3 $\pm$ 2.1 & 28.0 $\pm$ 1.4 & 21.6 $\pm$ 0.4 & 18.8 $\pm$ 0.3 & 26.4 $\pm$ 0.1 \\
\bottomrule
\end{tabular}
\end{table}

\section{Seed-level paired comparisons}
\label{app:paired}
 
Tables~\ref{tab:paired-coarse} and \ref{tab:paired-fine} give, for every backbone and target of Tables~\ref{tab:coarse-all} and \ref{tab:fine-all}, the paired difference between HOVE and the same-backbone visual-only baseline with its seed-based confidence interval, the paired $t$-test and Wilcoxon $p$-values, and a bootstrap interval over test images. 
Under test-set resampling, the per-target gains that remain clear are walls and the overall band on ResNet-50 and ViT-B/16 at coarse resolution, and walls and windows on ResNet-50 and ViT-B/16 together with windows on EfficientNet-B0 at fine resolution. 
 
\begin{table}[H]
\centering
\caption{Seed-level comparison of HOVE against the same-backbone visual-only baseline on the coarse-label task, as paired differences over the 10 training seeds. $\Delta$ is the mean per-seed difference HOVE minus visual-only with its $t$-based 95\% confidence interval, a positive value favouring HOVE. $p_t$ and $p_W$ are the two-sided paired $t$-test and exact Wilcoxon signed-rank $p$-values over the 10 seed-matched pairs. The last column is the 95\% percentile interval of $\Delta$ under a paired bootstrap over test images (2,000 resamples, averaged over seeds).}
\label{tab:paired-coarse}
\small
\begin{tabular}{llrrrr}
\toprule
Backbone & Target & $\Delta$ [95\% CI] & $p_t$ & $p_W$ & Bootstrap $\Delta$ [95\% CI] \\
\midrule
\multirow{5}{*}{ResNet-50} & Walls & 2.6 [0.8, 4.4] & 0.010 & 0.020 & [1.0, 4.2] \\
 & Windows & 1.5 [0.3, 2.6] & 0.017 & 0.027 & [$-$0.2, 3.0] \\
 & Roof & 0.9 [$-$0.7, 2.6] & 0.234 & 0.232 & [$-$0.9, 2.8] \\
 & Overall & 2.7 [1.0, 4.4] & 0.005 & 0.016 & [0.9, 4.5] \\
\midrule
\multirow{5}{*}{ViT-B/16} & Walls & 2.3 [1.3, 3.2] & $<$0.001 & 0.002 & [0.9, 3.6] \\
 & Windows & 1.4 [0.1, 2.7] & 0.038 & 0.049 & [$-$0.1, 2.8] \\
 & Roof & $-$1.0 [$-$3.5, 1.5] & 0.381 & 0.432 & [$-$2.9, 0.8] \\
 & Overall & 2.5 [0.6, 4.4] & 0.014 & 0.014 & [0.9, 4.2] \\
\midrule
\multirow{5}{*}{EfficientNet-B0} & Walls & 0.7 [$-$0.5, 1.8] & 0.237 & 0.432 & [$-$1.3, 2.5] \\
 & Windows & 1.4 [0.7, 2.1] & 0.001 & 0.004 & [$-$0.6, 3.4] \\
 & Roof & 1.0 [$-$0.7, 2.7] & 0.199 & 0.266 & [$-$1.0, 3.1] \\
 & Overall & 0.7 [$-$0.1, 1.4] & 0.070 & 0.084 & [$-$1.0, 2.4] \\
\bottomrule
\end{tabular}
\end{table}
 
\begin{table}[H]
\centering
\caption{Seed-level comparison of HOVE against the same-backbone visual-only baseline on the fine-label task, with columns as in Table~\ref{tab:paired-coarse}.}
\label{tab:paired-fine}
\small
\begin{tabular}{llrrrr}
\toprule
Backbone & Target & $\Delta$ [95\% CI] & $p_t$ & $p_W$ & Bootstrap $\Delta$ [95\% CI] \\
\midrule
\multirow{5}{*}{ResNet-50} & Walls & 2.1 [0.4, 3.8] & 0.021 & 0.037 & [0.2, 4.1] \\
 & Windows & 2.0 [$-$0.7, 4.8] & 0.131 & 0.131 & [0.1, 3.9] \\
 & Roof & $-$0.5 [$-$1.8, 0.8] & 0.376 & 0.432 & [$-$2.0, 0.9] \\
 & Overall & 0.7 [0.1, 1.3] & 0.034 & 0.051 & [$-$0.3, 1.7] \\
\midrule
\multirow{5}{*}{ViT-B/16} & Walls & 2.3 [0.6, 4.1] & 0.015 & 0.020 & [0.8, 3.9] \\
 & Windows & 2.0 [$-$0.6, 4.7] & 0.113 & 0.131 & [0.1, 3.8] \\
 & Roof & 1.6 [$-$0.6, 3.8] & 0.129 & 0.084 & [0.1, 3.2] \\
 & Overall & 1.3 [0.0, 2.6] & 0.052 & 0.049 & [0.1, 2.5] \\
\midrule
\multirow{5}{*}{EfficientNet-B0} & Walls & 1.7 [0.4, 3.0] & 0.014 & 0.027 & [$-$0.3, 3.8] \\
 & Windows & 2.6 [1.2, 4.0] & 0.002 & 0.002 & [0.7, 4.4] \\
 & Roof & $-$1.4 [$-$2.8, 0.0] & 0.044 & 0.049 & [$-$3.5, 0.3] \\
 & Overall & 0.7 [0.1, 1.4] & 0.033 & 0.064 & [$-$0.4, 1.9] \\
\bottomrule
\end{tabular}
\end{table}

\section{VLM attribute extraction protocol}
\label{app:extraction}
 
The prompt of extracting attributes is as follows.
 
\begin{verbatim}
You are an expert UK building surveyor. Inspect the street-level facade image
and predict only the physical building attributes that are visible or
reasonably inferable from the image.
Predict the following facade attributes. Use only the allowed values.
If a value is not visible or cannot be reasonably inferred, return null.
Respond with one valid JSON object only. Do not include markdown.
Fields:
- wall_type: cavity | solid_brick | solid_stone | solid_stone_granite |
  timber_frame | system_built | cob | other
- wall_insulation: filled_cavity | external | internal | none | partial |
  insulated | as_built
- construction_age_band: before 1900 | 1900-1929 | 1930-1949 | 1950-1966 |
  1967-1975 | 1976-1982 | 1983-1990 | 1991-1995 | 1996-2002 | 2003-2006 |
  2007-2011 | 2012 onwards
- glazed_type: single | double | triple
- glazed_area: Less Than Typical | Normal | More Than Typical
- property_type: House | Flat | Bungalow | Maisonette
- has_solar_pv: true | false
- has_solar_thermal: true | false
Return exactly these keys:
{
  "wall_type": null,
  "wall_insulation": null,
  "construction_age_band": null,
  "glazed_type": null,
  "glazed_area": null,
  "property_type": null,
  "has_solar_pv": null,
  "has_solar_thermal": null
}
\end{verbatim}

\begin{table}[H]
\centering
\caption{Settings of the attribute extraction run.}
\label{tab:extraction-settings}
\begin{tabular}{lp{0.68\linewidth}}
\toprule
Item & Value \\
\midrule
Model & Qwen/Qwen2.5-VL-7B-Instruct, open weights, no adapter, bfloat16, one NVIDIA A100 80 GB \\
Software & transformers 5.5.4, torch 2.8.0 with CUDA 12.8, qwen-vl-utils 0.0.14, Python 3.11 \\
Input image & The 640 $\times$ 640 Street View image as downloaded, RGB, with no cropping, augmentation, or enhancement. The model's processor resizes to a multiple of 28 pixels within 1,280 $\times$ 28 $\times$ 28 pixels (about 1.0 megapixel), so the image enters at essentially native resolution \\
Prompt & The single user turn above, identical for every image \\
Decoding & Greedy (do\_sample false, temperature 0, no top-p or top-k), at most 256 new tokens \\
Random seed & None set and none required, since greedy decoding is deterministic. Determinism was verified by three repeats (below) \\
Repetition & One generation per image, no re-prompting and no self-consistency voting \\
Faulty output & The parser takes the first JSON object in the response, including one inside a markdown fence. Missing keys, unparsable text, and values outside the allowed set are mapped to null. None of these cases occurred in the run \\
Throughput & 0.34 to 0.42 images per second on one A100, 2.4 to 2.9 seconds per image, over three full passes of the test split \\
\bottomrule
\end{tabular}
\end{table}
 
The response text is searched for the first JSON object, with a markdown fence stripped if present. Each of the eight keys is read from the object, a missing key gives null, a boolean key accepts true, yes, or 1 and false, no, or 0, and a categorical key is matched to the allowed values first exactly and then as a substring, with any other text, including none, unknown, and not visible, mapped to null.
 
All 3,912 responses were a single valid JSON object with exactly the eight requested keys, none was wrapped in a markdown fence, and no value lay outside the allowed set, so the parser's fallback rules were never exercised. Null was returned for wall insulation in 1,491 images (38.1\%) and for every other attribute in at most 8 images (0.2\%).
 
The extraction was repeated three times on the 783 test images with identical settings. Every attribute of every image was identical across the three repeats and identical to the cached values used in the paper, so run-to-run agreement is 100\% for all eight attributes.

\bibliographystyle{elsarticle-num} 
\bibliography{reference}

\end{document}